\documentclass[manuscript,nonacm]{acmart}

\usepackage{array}
\usepackage{multirow}
\usepackage{framed}
\usepackage{listings}
\usepackage{algorithm}
\usepackage{algorithmic}

\lstdefinestyle{leafprompt}{%
  basicstyle=\fontsize{7}{8.4}\selectfont\ttfamily,
  columns=fullflexible,
  keepspaces=true,
  breaklines=true,
  breakatwhitespace=false,
  showstringspaces=false,
  frame=tb,
  rulecolor=\color{black},
  framerule=0.3pt,
  framesep=4pt,
  xleftmargin=0pt,
  xrightmargin=0pt,
  captionpos=t
}

\title[Learning from Evolving Analyses for Multi-Agent Failure Attribution]{Beyond Correctness: Learning from Evolving Analyses for Multi-Agent Failure Attribution}

\author{Hongan Li}
\authornote{This work was conducted during the author's internship at the Institute of Future Technology, Fudan University.}
\orcid{0009-0005-1028-2317}
\email{2263047@mail.dhu.edu.cn}
\affiliation{%
  \department{School of Information and Intelligent Science}
  \institution{Donghua University}
  \city{Shanghai}
  \country{China}
}
\affiliation{%
  \institution{Fudan University}
  \department{Institute of Future Technology}
  \city{Shanghai}
  \country{China}
}

\author{Guoqing Xia}
\orcid{0009-0009-4878-2287}
\email{guoqingxia158@163.com}
\affiliation{%
  \department{School of Information and Intelligent Science}
  \institution{Donghua University}
  \city{Shanghai}
  \country{China}
}

\author{Lipeng Ma}
\authornote{Corresponding authors: Lipeng Ma and Bo Xu.}
\orcid{0000-0001-5974-5988}
\email{lpma21@m.fudan.edu.cn}
\affiliation{%
  \institution{Fudan University}
  \department{Institute of Future Technology}
  \city{Shanghai}
  \country{China}
}

\author{Bin Liang}
\orcid{0000-0003-3216-9014}
\email{liangbin@fudan.edu.cn}
\affiliation{%
  \institution{Fudan University}
  \department{Institute of Future Technology}
  \city{Shanghai}
  \country{China}
}

\author{Sihang Jiang}
\orcid{0000-0002-0736-6457}
\email{jiangsihang@fudan.edu.cn}
\affiliation{%
  \institution{Fudan University}
  \department{Institute of Future Technology}
  \city{Shanghai}
  \country{China}
}

\author{Yanghua Xiao}
\orcid{0000-0001-8403-9591}
\email{shawyh@fudan.edu.cn}
\affiliation{%
  \institution{Fudan University}
  \department{College of Computer Science and Artificial Intelligence}
  \city{Shanghai}
  \country{China}
}

\author{Bo Xu}
\authornotemark[3]
\orcid{0000-0002-2083-4307}
\email{xubo@dhu.edu.cn}
\affiliation{%
  \department{School of Information and Intelligent Science}
  \institution{Donghua University}
  \city{Shanghai}
  \country{China}
}

\renewcommand{\shortauthors}{Li et al.}

\newcommand{\resulttablestyle}{%
  \fontsize{8}{10}\selectfont
  \renewcommand{\arraystretch}{1.05}%
  \setlength{\tabcolsep}{3pt}%
}
\newcommand{\resultheading}[1]{%
  \par\noindent\textit{#1}\enspace\ignorespaces
}
\newcommand{\caseheading}[1]{%
  \par\noindent\textit{#1}\enspace\ignorespaces
}
\newenvironment{rqanswer}[1]{%
  \setlength{\fboxsep}{6pt}%
  \MakeFramed{\advance\hsize-\width\FrameRestore}%
  \noindent\textbf{Answer to RQ#1.}\enspace\ignorespaces
}{%
  \endMakeFramed
}
\newcommand{\resulttablenote}[1]{%
  \par\smallskip%
  {\fontsize{7}{8.5}\selectfont\raggedright #1\par}%
}

\begin{document}
\raggedbottom

\begin{abstract}
In multi-agent systems using large language models (LLMs), errors can propagate between agents, making the responsible agent and decisive error step harder to identify. Existing approaches include direct LLM analysis and agentic investigation. Direct analysis may overlook execution context, while agentic investigation needs failure-specific knowledge to select and interpret evidence. To meet this need, experiential learning can derive guidance from past investigations. However, applying it to failure attribution poses two challenges---assessing whether attribution reasoning is sound and identifying how evidence resolves earlier responsibility questions. We propose \textbf{LEAF} (Learning from Evolving Analyses of Failures), which learns reusable attribution guidance from how responsibility judgments and their supporting reasoning evolve through evidence-based review. LEAF compares initial and reviewed analyses to derive experience even when attribution is unchanged. It checks this experience against source cases before generalizing it for new investigations. With two LLMs on TraceElephant and Who\&When, LEAF achieves the highest exact step-level and joint attribution accuracy among compared methods, exceeding the experience-learning baseline by 1.54--7.27 pp on both metrics. In an ablation, LEAF achieves higher joint accuracy by comparing analyses than by learning from reviewed analyses alone.
Our source code is available at \url{https://github.com/hu89h/LEAF}.
\end{abstract}



\maketitle

\section{Introduction}
\label{sec:introduction}

In multi-agent systems built on large language models (LLMs), specialized agents coordinate actions and exchange intermediate results to complete complex tasks~\cite{guo2024multiagents}. Errors can propagate through these interactions, and later agents may have the duty and opportunity to detect or correct them~\cite{chen-etal-2026-seeing}. When an execution fails, multi-agent failure attribution aims to identify the failure-responsible agent and decisive error step, helping developers locate failure sources and direct repair efforts~\cite{pmlr-v267-zhang25cq,chen-etal-2026-seeing}. Determining responsibility therefore requires examining agents' recorded inputs, actions, and outputs as evidence to distinguish competing explanations, including whether an earlier error or a later failure to detect or correct it was decisive.

Existing approaches to failure attribution include direct LLM methods and agentic methods. The first approach, direct LLM attribution, analyzes execution records by reading them in full, reading them incrementally, or narrowing the search interval~\cite{pmlr-v267-zhang25cq}. Long inputs can obscure decisive evidence, while incremental reading and interval reduction can omit context needed to interpret an error, limiting attribution accuracy~\cite{sun2026scope}. The second approach, agentic attribution, supports selective record inspection and structured assessment of attribution candidates~\cite{chen-etal-2026-seeing}. For example, SDBL~\cite{sun2026scope} narrows the failure-containing scope before localization, optionally using predefined failure patterns, while RAFFLES~\cite{zhu-etal-2026-raffles} uses criterion-based evaluator feedback to revise attributions and reasoning. These procedures structure the investigation, but selecting and interpreting evidence still depends on knowledge of multi-agent failure patterns that general-purpose LLMs may lack~\cite{sun2026scope}. Experiential learning can provide this kind of guidance by drawing on reflection and comparison of past task attempts, improving subsequent performance without updating model parameters~\cite{shinn2023reflexion,zhao2024expel,gupta-etal-2024-metareflection}. For example, Trace2Skill~\cite{ni2026trace2skilldistilltrajectorylocallessons} consolidates experience from successful and failed agent trajectories into procedural guidance for subsequent tasks. Applying experiential learning to past attribution investigations offers a way to learn which evidence to gather and how to interpret it when assessing responsibility. However, learning useful attribution guidance from these investigations presents two challenges.

\begin{figure}[!htbp]
  \centering
  \includegraphics[width=\linewidth]{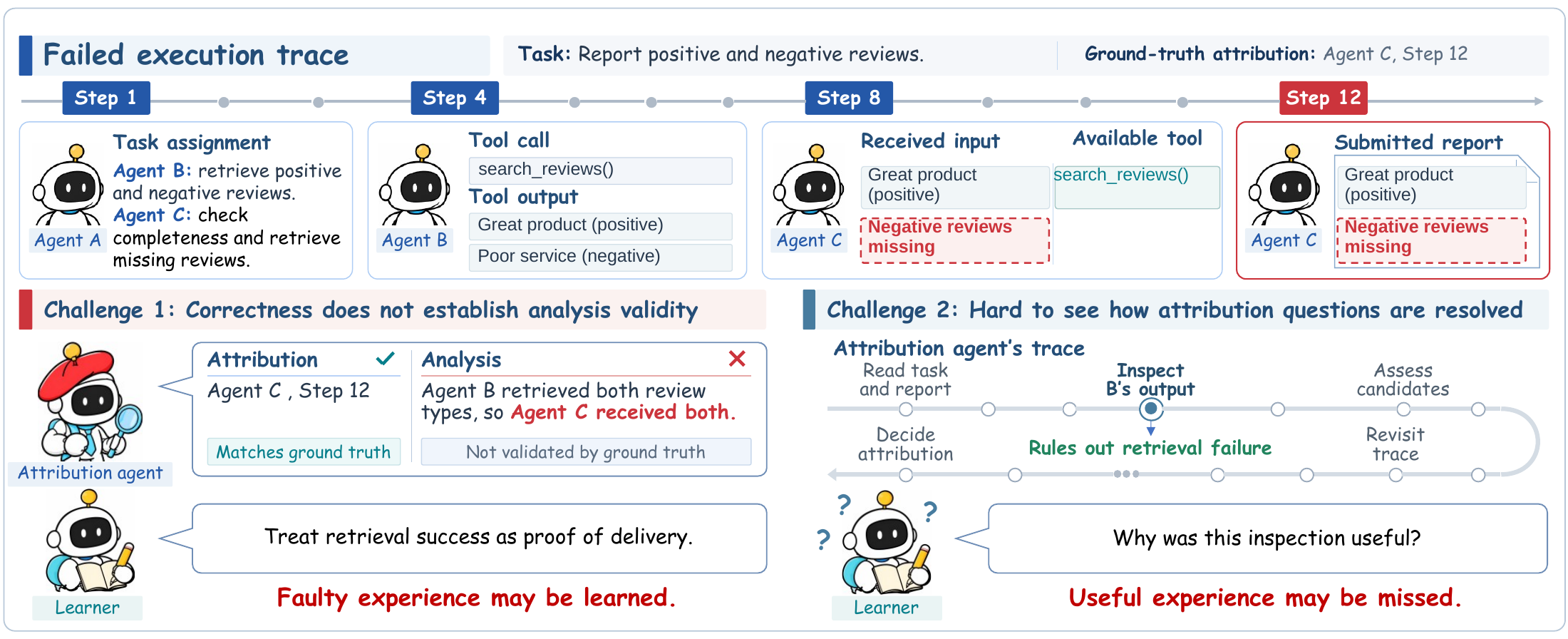}
  \caption{Two challenges in learning from attribution investigations: assessing analysis validity and identifying how attribution questions are resolved.}
  \Description{A failed execution and two learning challenges. At Step 1, A assigns B to retrieve positive and negative reviews and C to check completeness and retrieve missing reviews. B retrieves both types at Step 4. At Step 8, C receives only positive reviews and has access to search_reviews. At Step 12, C submits a report lacking negative reviews. The ground-truth attribution is C at Step 12. In the left panel, the attribution agent selects C at Step 12 but incorrectly infers that C received both review types because B retrieved both. Attribution correctness is evaluated, but the analysis is not. The learner adopts the faulty rule that retrieval success proves delivery. In the right panel, the attribution agent's trace includes reading the task and report, inspecting B's output, assessing candidates, revisiting the trace, and making an attribution judgment. Inspecting B's output rules out retrieval failure. The learner asks why this inspection was useful, illustrating the risk of missing useful experience.}
  \label{fig:motivation}
\end{figure}

\textbf{Challenge 1: Attribution correctness does not establish analysis validity.} Comparing a predicted attribution with ground truth evaluates whether the selected agent and error step are correct~\cite{pmlr-v267-zhang25cq,chen-etal-2026-seeing}, but does not establish whether the premises and reasoning used to assign responsibility are valid. A correct attribution can rely on a false premise, while an incorrect attribution can still contain valid reasoning about individual agents' responsibility. Studies of software-engineering agents likewise report misinterpretations of tool results within successful trajectories~\cite{bouzenia2025understanding}. In the example in Figure~\ref{fig:motivation}, Agent B retrieves positive and negative customer reviews, but Agent C receives only positive reviews and submits an incomplete report. C has the duty to check completeness and the means and opportunity to retrieve missing reviews before submission. The attribution agent correctly selects C at Step 12, yet falsely infers that C received both review types because B retrieved them. If attribution correctness alone is used to judge which reasoning to learn from, the unsupported inference that retrieved information necessarily reached the downstream agent may be retained as experience, while valid reasoning from an investigation with an incorrect attribution may be discarded.

\textbf{Challenge 2: Investigation actions and conclusions alone do not reveal how attribution questions are resolved.} Even when a responsibility judgment is justified, learning from the investigation requires relating its findings to the earlier uncertainties or mistaken interpretations they address. Obtaining previously unknown evidence and correcting the interpretation of evidence already observed can support the same responsibility judgment but imply different guidance for subsequent investigations. In the right panel of Figure~\ref{fig:motivation}, the incomplete report alone does not distinguish a retrieval failure by B from an omission at a later stage. Inspecting B's output confirms that negative reviews were retrieved, excluding retrieval failure as the source of the omission. Learning from this inspection requires relating the finding to that earlier uncertainty, rather than merely recording the action and the final attribution to C.

\begin{samepage}
We propose \textbf{LEAF} (Learning from Evolving Analyses of Failures), which learns reusable attribution guidance from how responsibility judgments and their supporting reasoning evolve through evidence-based review. An attribution agent first investigates each case independently, recording its attribution judgments and supporting evidence and reasoning in an initial analysis. When the initial attribution is incorrect, its disagreement with the ground-truth attribution directs further investigation; when it is correct, a separate analysis reviewer identifies questionable premises and inferences. The attribution agent examines these issues against execution records and documents the resulting judgments and their grounds in a reviewed analysis. Comparing the two analyses reveals how evidence confirms or revises the grounds for selecting or excluding candidates. LEAF turns these findings into proposed experience items specifying what evidence to seek and how to interpret it in similar cases, even when the final attribution remains unchanged. A reviewed case judgment does not by itself justify guidance for similar cases, so LEAF checks the proposed items and their applicability conditions against source evidence. It then generalizes accepted items by combining overlapping guidance, connecting complementary findings, and clarifying applicability conditions. LEAF uses the generalized experience to update a predefined initial attribution guide for evidence gathering and interpretation in new cases.\par
\end{samepage}

We evaluate LEAF on two failure-attribution benchmarks, \textbf{TraceElephant} and \textbf{Who\&When}. LEAF achieves the highest exact step-level accuracy and joint attribution accuracy among the compared methods across all evaluated settings, exceeding the experience-learning baseline by 1.54--7.27 pp on both metrics. In the ablation study, LEAF achieves higher joint attribution accuracy when it learns by comparing the initial and reviewed analyses than when it learns from the reviewed analyses alone. This gain suggests that analysis evolution is a useful source of attribution experience. In most cross-model transfer settings, the target model achieves higher joint attribution accuracy with experience learned by another model than with the predefined attribution guide alone.

Our main contributions can be summarized as follows:
\begin{itemize}
  \item We identify two limitations in learning from attribution investigations: attribution correctness does not establish the validity of its supporting reasoning, and investigation actions and final conclusions alone do not reveal how earlier attribution questions were resolved.
  \item We propose LEAF, which learns from the evidence-based evolution of attribution judgments and their supporting reasoning. By comparing initial and reviewed analyses, it identifies how evidence resolves responsibility questions and derives guidance that is reviewed against source cases and generalized for new investigations.
  \item On two failure-attribution benchmarks, LEAF achieves the highest exact step-level and joint attribution accuracy among the compared methods and improves joint accuracy over learning from reviewed analyses alone. Cross-model evaluation further shows that guidance learned by one model can improve another model's attribution accuracy.
\end{itemize}

\section{Related Work}
\label{sec:related-work}

\subsection{LLM-Based Multi-Agent Systems}
\label{sec:related-systems}

LLM-based multi-agent systems coordinate specialized agents through communication and shared task artifacts~\cite{wang2024agents,xi2025agents,guo2024multiagents}. CAMEL~\cite{li2023camel} and AutoGen~\cite{wu2024autogen} organize role-based dialogue and programmable interactions. In software development~\cite{liu2026seagents}, ChatDev~\cite{qian2024chatdev} and MetaGPT~\cite{hong2024metagpt} coordinate design, coding, and testing through role assignments and intermediate deliverables, passing the results of one subtask to subsequent roles. Their interdependent activities can involve incomplete or inconsistent information~\cite{grosz1996collaborative,tambe1997teamwork}. Because later agents act on information passed between roles, interpreting a failure requires considering their responsibilities and the information they actually received~\cite{chen-etal-2026-seeing}.

Reliability research examines execution quality and the failures that arise during agent collaboration: benchmarks evaluate execution progress and collaboration quality~\cite{ma2024agentboard,zhu2025multiagentbench}, while failure analyses characterize unsuccessful executions and recurring failure modes~\cite{liu2024agentbench,cemri2025mast}. During execution, MASC~\cite{shen-etal-2026-metacognitive} detects anomalous steps and triggers a correction agent to revise the acting agent's output before the output reaches downstream agents. These efforts assess and improve execution behavior; failure attribution focuses on responsibility for a particular failed execution.

\subsection{Multi-Agent Failure Attribution}
\label{sec:related-attribution}

Multi-agent failure attribution seeks to identify the responsible agent and decisive error step in a failed execution. Existing benchmarks define the decisive error differently. Who\&When~\cite{pmlr-v267-zhang25cq} selects the earliest error whose correction could lead to success, holding earlier steps fixed while allowing later actions to adapt. TraceElephant~\cite{chen-etal-2026-seeing} identifies the earliest point at which failure becomes inevitable, considering agents' responsibilities and remaining recovery opportunities. The criteria can therefore assign responsibility to different steps.

Assessing responsibility requires examining candidate errors against execution evidence and the applicable attribution criterion. Direct LLM methods use All-at-Once, Step-by-Step, or Binary Search to inspect full records, read them incrementally, or narrow the search interval~\cite{pmlr-v267-zhang25cq}. Even with the full record, how effectively LLMs use context depends on where relevant information appears, whether the input includes irrelevant content, and how complex the task is~\cite{liu2024lost,shi2023distracted,hsieh2024ruler}. Incremental inspection and bisection can omit events needed to interpret an error~\cite{sun2026scope}. Agentic methods support more selective inspection of the available records. TraceElephant's Static Agentic method~\cite{chen-etal-2026-seeing} navigates records as questions arise, while Scope Delineation Before Localization (SDBL)~\cite{sun2026scope} first narrows the failure-containing scope, optionally using predefined failure patterns, before locating the error. To refine candidate judgments, RAFFLES~\cite{zhu-etal-2026-raffles} uses evaluator feedback to assess whether an attributed action constitutes an error, whether it is the earliest critical error, and whether it is decisive for task failure, revising the attribution and its reasoning accordingly.

Beyond inspecting the recorded execution, some methods obtain additional evidence through new executions. TraceElephant's Dynamic Agentic method~\cite{chen-etal-2026-seeing} intervenes at candidate steps and observes short continuations. FAMAS~\cite{ge2026famas} estimates action suspiciousness through trajectory abstraction and spectrum analysis of repeated executions.

\subsection{Experiential Learning for LLM Agents}
\label{sec:related-experience}

Experiential learning turns past task experience into guidance for subsequent behavior~\cite{luo2026memory}. We focus on experience represented as textual guidance for subsequent task execution. Reflexion~\cite{shinn2023reflexion} generates reflections from task feedback and stores them in episodic memory for later attempts. ExpeL~\cite{zhao2024expel} compares successful and failed attempts and abstracts common practices from groups of successes, while MetaReflection~\cite{gupta-etal-2024-metareflection} generalizes past reflections into instructions, retaining or reverting updates according to subsequent task performance.

Reusing experience requires both preserving relevant aspects of past execution and maintaining the usefulness of the resulting guidance. Agent Workflow Memory~\cite{wang2025awm} extracts recurring workflows, and MetaFlowLLM~\cite{fan2025metaflows} organizes workflows and subtasks in a hierarchical experience tree. Experiential Co-Learning~\cite{qian-etal-2024-experiential} learns useful transitions between intermediate software solutions, bypassing redundant steps and retrieving transitions for new tasks. Beyond representing experience for reuse, maintenance methods address whether stored guidance remains useful for subsequent tasks. ReMe~\cite{cao2026reme} combines context-adaptive reuse with utility-based refinement, while Xiong et al.~\cite{xiong2026memory} identify error propagation and experience--task mismatch as causes of memory failure.

For failure attribution, relevant learning materials include both failed executions and the investigations used to establish responsibility. CORRECT~\cite{pmlr-v306-yu26x} learns error schemas from annotated executions, capturing error signatures, contextual conditions, and detection heuristics. It retrieves relevant schemas to guide new cases and refines them through evaluation on past trajectories. Trace2Skill~\cite{ni2026trace2skilldistilltrajectorylocallessons} derives procedural guidance from successful and failed task trajectories and consolidates it hierarchically; its failure analysts can inspect artifacts and validate candidate fixes. For attribution, Trace2Skill uses investigation trajectories as the source of procedural guidance. LEAF also learns from attribution investigations. It compares the initial and reviewed analyses to link each review finding to the earlier responsibility judgment and reasoning it confirms or revises. This comparison shows which findings resolved earlier attribution questions and how they did so, providing guidance for similar investigations.

\section{Approach}
\label{sec:approach}

\subsection{Problem Formulation}
\label{sec:method-problem}

Multi-agent failure attribution uses the original task description, execution trace, and available context to identify the responsible agent and decisive error step. The context includes agents' duties and tool access, as well as any reference result for the original task. Let $M$ denote this attribution input and $\tau=\langle r_1,\ldots,r_T\rangle$ the execution trace. Each record $r_j$ retains its original step index $j$ and identifies the associated agent $a_j$ (including functional components in TraceElephant), together with the recorded inputs, actions, outputs, or tool results available at that step. The prediction is selected from the agent--step pairs in $\tau$:
\begin{equation}
\label{eq:attribution-task}
\hat y=(\hat a,\hat s)\in\{(a_j,j)\mid j=1,\ldots,T\},
\end{equation}
where $\hat a$ is the predicted responsible agent and $\hat s$ is the step index in the original trace. The decisive error is defined by the applicable benchmark criterion (Section~\ref{sec:related-attribution}).

To support attribution in new cases, LEAF learns a guide from $n$ annotated failure cases. Each case $i$ provides an attribution input $M_i$ and a ground-truth attribution $y_i=(a_i,s_i)$, together with any accompanying explanation. A predefined initial guide, $G_{\mathrm{init}}$ (Listing~\ref{lst:initial-guide}), supplies common instructions for investigating failures. The learning objective is to augment and correct $G_{\mathrm{init}}$ using experience from these cases, producing $G_{\mathrm{learned}}$ for attributing new failures.

\subsection{Overview}
\label{sec:method-overview}

\begin{figure}[!htbp]
  \centering
  \includegraphics[width=\linewidth]{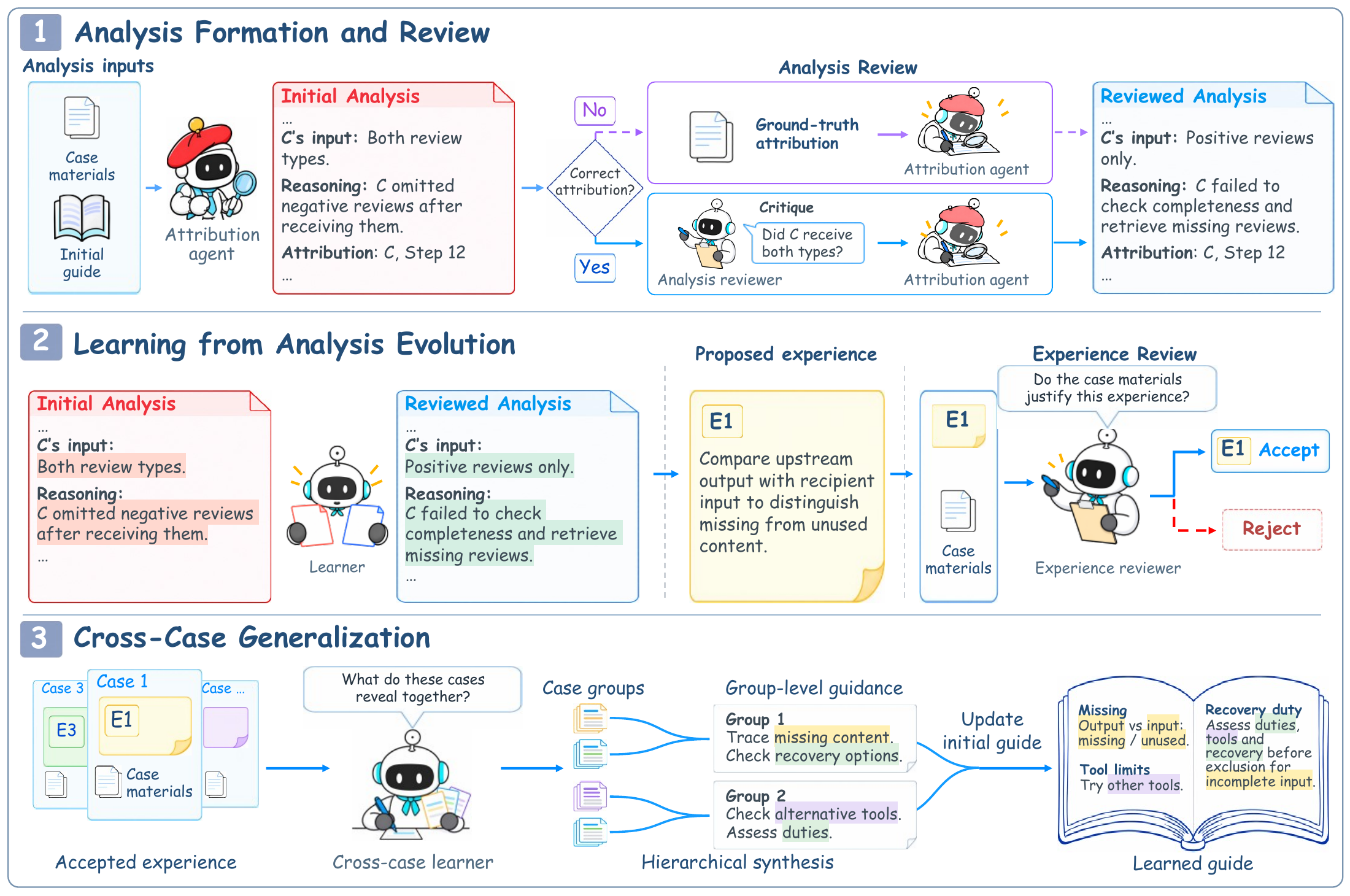}
  \caption{Overview of LEAF: learning attribution experience from evolving analyses.}
  \Description{Three numbered stages show LEAF. Stage 1 takes case materials and an initial guide as inputs. An attribution agent forms an initial analysis, followed by a review path selected according to attribution correctness. The incorrect-attribution path provides the ground-truth attribution; the correct-attribution path uses critiques from an analysis reviewer. In the example, the initial analysis assumes that C received both review types and omitted negative reviews. The reviewed analysis records that C's input contained only positive reviews and identifies a failure to check completeness and retrieve missing reviews. Both analyses attribute responsibility to C at Step 12. Stage 2 places the initial and reviewed analyses alongside a learner, with revised statements highlighted. Proposed experience E1 compares upstream output with recipient input to distinguish missing from unused content. An experience reviewer assesses E1 using case materials and accepts or rejects it. Stage 3 compares accepted experience from multiple cases through hierarchical synthesis. Group 1 traces missing content and examines recovery options; Group 2 examines alternative tools and duties. The group outputs are combined to update the initial guide. The learned guide illustrates distinctions between missing and unused content, alternatives to unavailable tools, and the duties, tools, and recovery opportunities to assess before excluding an agent because its input was incomplete.}
  \label{fig:method-overview}
\end{figure}

LEAF traces how responsibility judgments and their supporting reasoning evolve as execution evidence is examined and reinterpreted, learning from this evolution to guide similar investigations (Figure~\ref{fig:method-overview}). It first forms an initial analysis through an independent investigation, then reviews its premises and inferences against case evidence to produce a reviewed analysis (Section~\ref{sec:method-formation}). An LLM learner compares the initial and reviewed analyses to identify which evidence-gathering procedures or interpretations resolved earlier questions about responsibility, turning these findings into experience that guides evidence selection and interpretation in similar cases. A separate reviewer assesses the proposed experience against its source case, accepting supported items and rejecting unsupported ones (Section~\ref{sec:method-within-case}). Cross-case generalization combines the accepted experience by merging overlapping guidance, connecting complementary findings, and clarifying applicability conditions. LEAF uses the resulting guidance to update $G_{\mathrm{init}}$ and produce $G_{\mathrm{learned}}$ for attributing new failures (Section~\ref{sec:method-integration}).

\subsection{Representation of Attribution Analysis}
\label{sec:method-analysis}

To support review and comparison of attribution judgments across analysis versions, LEAF records the investigation of case $i$ in an attribution analysis $A_i$ that explicitly links execution findings to responsibility judgments. Candidate assessments explain how execution findings, agents' duties, and the attribution criterion support selecting or excluding each candidate $(a_j,j)$. The analysis has four sections:
\begin{itemize}
  \item \textbf{Task requirements.} The attribution task's objective, required output, available materials, and criteria and constraints for selecting the responsible agent and decisive error step.
  \item \textbf{Execution findings.} The discrepancy between the execution outcome and the original task objective; observed facts and the findings inferred from them, with source locations and explanations of the inferences or calculations involved.
  \item \textbf{Candidate assessments.} For each candidate, the original execution step and source references, observed behavior and relevant subsequent events, and the judgment drawn from them with its reasons, contrary evidence, and unresolved questions. Guide instructions that materially influence a judgment are recorded together with how they are applied.
  \item \textbf{Attribution.} The current prediction $\hat y_i$, the reasons for preferring this candidate to alternatives, and unresolved questions affecting the choice.
\end{itemize}

In Figure~\ref{fig:motivation}, B's output establishes that both review types were retrieved. The attribution agent incorrectly infers from this finding that C received both types and holds C responsible for omitting the negative reviews. Linking this judgment to the premise about C's input and the cited output makes the inference from retrieval to receipt available for review. Listing~\ref{lst:analysis-recording} gives the core analysis-recording instructions.

\subsection{Analysis Formation and Review}
\label{sec:method-formation}

LEAF first investigates each case independently, recording its attribution judgments and supporting reasoning in an initial analysis, $A_i^{\mathrm{init}}$. It then examines the premises and inferences behind these judgments against the case evidence, producing a reviewed analysis, $A_i^{\mathrm{rev}}$, that records the findings and reasons for retaining or revising the judgments. Both analyses are retained for subsequent comparison and experience learning.

\subsubsection{Initial Analysis Formation}
\label{sec:method-investigation}

The attribution agent forms its initial judgments by investigating case $i$ using $M_i$ and the fixed guide $G_{\mathrm{init}}$, without access to $y_i$ or its explanation. It inspects execution records $r_j$ to establish what the candidate agents did, what information they received, and how their actions relate to the failure. It interprets this evidence in light of agents' duties, system context, and relevant guide instructions, compares candidates under the applicable attribution criterion, and records its findings and reasoning in $A_i^{\mathrm{init}}$. $A_i^{\mathrm{init}}$, including the initial prediction $\hat y_i^{\mathrm{init}}$, is retained unchanged for comparison with $A_i^{\mathrm{rev}}$. Comparing $\hat y_i^{\mathrm{init}}$ with $y_i$ determines the initial review path.

\subsubsection{Analysis Review}
\label{sec:method-review}

Whether the initial attribution matches the annotation determines the starting point for review. A match alone does not establish the validity of the premises or inferences. When the prediction differs from the annotation, the attribution agent investigates why it selected a different candidate. A correct attribution provides no comparable lead, requiring an active search for questionable premises, inferential gaps, or overlooked evidence. Let $\rho$ denote the initial review-path selection:
\begin{equation}
\label{eq:review-route}
\rho(\hat y_i^{\mathrm{init}},y_i)=
\begin{cases}
\text{Ground-Truth-Guided Review}, & \hat y_i^{\mathrm{init}}\ne y_i,\\
\text{Critique-Guided Review}, & \hat y_i^{\mathrm{init}}=y_i.
\end{cases}
\end{equation}
Both paths examine the reasoning behind candidate selection and exclusion using the execution records, system context, and relevant guide instructions. The attribution agent records new findings, reinterpretations, and corrected inferences in $A_i^{\mathrm{rev}}$, explaining why each judgment is retained or revised and what remains unresolved. Candidate assessments retain their links to the original steps $j$ and can include previously overlooked candidates. Appendix~\ref{app:analysis-prompts} presents the core review instructions.

\setcounter{secnumdepth}{4}
\paragraph{Ground-Truth-Guided Review}
\label{sec:method-ground-truth-review}
Resolving disagreement with the annotation requires examining why the original candidate was preferred and how the annotated candidate was assessed. The attribution agent therefore receives $y_i$ and examines any explanation that accompanies it. The agent checks whether the annotated candidate was excluded or insufficiently considered and reassesses the premises and inferences behind candidate selection using the execution records and system context. The use of explanatory feedback is informed by research on transfer in human learning~\cite{butler2013explanation}.

\paragraph{Critique-Guided Review}
\label{sec:method-critique-review}
To uncover questionable reasoning behind an initially correct attribution, LEAF uses a separate analysis reviewer to check $A_i^{\mathrm{init}}$ against the execution records and formulate critiques. The ground-truth attribution and its explanation are withheld to encourage assessment of the recorded reasoning without confirmation of the selected answer, a precaution informed by research on outcome and hindsight bias in human judgment~\cite{baron1988outcome,fischhoff2025hindsight}. Each critique identifies a questionable premise, an inferential gap, or overlooked evidence, explains its relevance to candidate selection, and specifies what needs to be established and which records to inspect. The attribution agent, also without access to the annotation, examines both the disputed judgment and the critique against the original materials, using the findings to retain or revise the affected judgments and their supporting reasoning. For each critique, it records a response that points to the relevant findings and reasons in the analysis, adding any explanation missing from the analysis. The critiques and responses are retained alongside the analyses for experience learning. If reassessment changes the attribution so that it no longer matches $y_i$, the discrepancy is examined through ground-truth-guided review; $A_i^{\mathrm{rev}}$ denotes the resulting analysis after any such additional review.

The example in stage 1 of Figure~\ref{fig:method-overview} illustrates how review can correct the reasoning while preserving a correct attribution. Inspecting C's input, which contains only positive reviews, refutes the inference that B's successful retrieval meant C received both review types. C remains responsible at Step 12, but for failing to check completeness and retrieve missing reviews despite its duty and opportunity to do so.

\setcounter{secnumdepth}{3}
\subsection{Learning from Analysis Evolution}
\label{sec:method-within-case}

LEAF compares initial and reviewed analyses to identify the evidence checks and interpretations that resolved attribution questions, using these findings to propose experience for similar cases. The proposed experience is independently reviewed against its source case before cross-case generalization.

\subsubsection{Experience Learning}
The LLM learner uses the initial analysis $A_i^{\mathrm{init}}$ to identify the original premises, inferences, and candidate judgments. It then links each finding in the reviewed analysis $A_i^{\mathrm{rev}}$ to the earlier reasoning or judgment that the finding confirms or revises. This comparison reveals whether an attribution question was resolved by obtaining a previously unknown fact, confirming an uncertain premise, or correcting the interpretation of evidence already observed. The learner uses these distinctions to determine what evidence to seek or check and how to interpret it in similar investigations. Confirming or correcting the grounds for a judgment therefore provides experience even when the selected agent and step remain unchanged. Revisiting the original reasoning draws on research on how students learn by reflecting on the reasoning behind their own errors~\cite{heemsoth2016reflections}.

To turn this understanding into guidance for similar cases, the learner identifies which evidence-gathering procedure or interpretation helped resolve the original question and specifies its applicability conditions. The retained critiques and responses, denoted by $\mathcal C_i$, provide further context on the issues examined; $\mathcal C_i=\varnothing$ when no critiques were generated. Using $M_i$, $y_i$, and any accompanying explanation, the learner checks which findings and premises support the proposed procedure, interpretation, and conditions. If $G_{\mathrm{init}}$ influenced the original judgment, the learner uses the record of how the attribution agent applied the guide, along with the review findings to distinguish a defect in the guide from its misapplication, grounding any proposed change in that distinction. The learner revises or discards unsupported items and submits the resulting experience items $\mathcal E_i$ for independent review:
\begin{equation}
\label{eq:experience-learning}
\mathcal E_i=\mathcal L\!\left(A_i^{\mathrm{init}},A_i^{\mathrm{rev}};\mathcal C_i,M_i,y_i,G_{\mathrm{init}}\right).
\end{equation}
Here, $\mathcal L$ denotes analysis comparison and experience learning. Investigative actions and their interpretations are kept together in an item $e\in\mathcal E_i$ when they jointly address an attribution question; independently useful procedures or interpretations form separate items.

Each proposed item makes its intended use and case-specific justification explicit through four elements:
\begin{itemize}
  \item \textbf{Applicability.} The attribution question and conditions under which the experience applies.
  \item \textbf{Investigation and interpretation.} What to investigate and what the evidence can establish when selecting or excluding candidates.
  \item \textbf{Supporting evidence and reasoning.} How the case findings and necessary premises justify the experience, including the original judgment, reasons for retaining or revising it, and source links to the analyses and execution records.
  \item \textbf{Guide update.} The addition, extension, or correction to the initial guide. An extension or correction identifies the affected guidance, the intended change, and its grounds.
\end{itemize}

\subsubsection{Experience Review}
Evidence supporting a case-specific judgment does not necessarily justify the guidance proposed for similar cases. A separate LLM experience reviewer therefore checks each item $e\in\mathcal E_i$ against $G_{\mathrm{init}}$, the attribution agent's complete investigation traces and analyses, and $M_i$, including records not cited by the learner.

The reviewer verifies the factual premises and inferences, searching the source case for observations that contradict the proposed experience where its conditions hold. Claims that an event did not occur or that information was absent require records covering the relevant execution or input. The reviewer also assesses whether an attribution agent investigating a new case can recognize the stated conditions and apply the experience. The reviewer checks the proposed update against the initial guide: an addition must provide new guidance, while an extension or correction must identify the affected guidance and justify the proposed change. The reviewer accepts an item as submitted when it satisfies these requirements; otherwise, it rejects the item and explains why. Let $R_i(e)$ denote this review decision for item $e$ from case $i$. The accepted set is
\begin{equation}
\label{eq:experience-acceptance}
\mathcal E_i^{+}=\left\{e\in\mathcal E_i\mid R_i(e)=\text{accept}\right\}.
\end{equation}
The items in $\mathcal E_i^{+}$ pass unchanged to cross-case generalization, together with their supporting evidence, reasoning, and review decisions. The core learning and review instructions appear in Appendix~\ref{app:experience-prompts}.

\subsection{Cross-Case Generalization}
\label{sec:method-integration}

The cross-case learner compares the accepted items from $\{\mathcal E_i^{+}\}_{i=1}^{n}$ to determine how the items can be used together in new investigations. It compares the attribution questions, inspected evidence, and judgments supported by each item, combining equivalent guidance while retaining its sources and applicability conditions. For complementary items, it identifies how findings from one procedure inform another procedure or a responsibility judgment. When similar observations lead to different judgments, it compares duties, access, timing, and recovery opportunities to identify the conditions explaining the difference. The learner examines conflicts under the same conditions, including competing guide changes, against the source evidence and reasoning; the learner excludes items contradicted by the source evidence or involved in unresolved conflicts and explains each exclusion. The learner traces newly inferred relationships or conditions to the contributing cases and applies the experience review criteria in Section~\ref{sec:method-within-case} to assess them, recording its reasoning. Unsupported relationships are omitted while independently justified experience is retained. The retained guidance forms the proposed additions, extensions, or corrections to the initial guide.

Each case contributes experience with applicability conditions and supporting evidence and reasoning, so the material for cross-case comparison grows as cases accumulate. LEAF therefore uses hierarchical synthesis~\cite{ni2026trace2skilldistilltrajectorylocallessons} to limit each comparison to a group of inputs while retaining the evidence needed to revisit its decisions at higher levels (stage 3 of Figure~\ref{fig:method-overview} and Algorithm~\ref{alg:cross-case-generalization}). Each nonempty $\mathcal E_i^{+}$ enters as one input, keeping experience from the same case together. $\operatorname{Partition}$ forms fixed groups of $g$ inputs, with $g\ge2$ and a possibly smaller final group. Within each group, $\operatorname{Compare}$ performs the preceding cross-case comparison and uses $G_{\mathrm{init}}$ to distinguish additions from extensions or corrections to existing guidance. A group's decisions may need to be reconsidered in light of other cases, so its output retains selected guidance and proposed changes with their conditions and sources, together with a record of which items were adopted or excluded and why. Higher levels compare these outputs and revisit the referenced items and evidence when findings from other groups warrant reconsidering a decision; the learner explains how the broader evidence addresses the original reasons. The final $\operatorname{CompareAndEdit}$ step applies the adopted additions, extensions, and corrections to $G_{\mathrm{init}}$ to produce $G_{\mathrm{learned}}$, preserving unaffected guidance and established conditions and checking the complete guide for incompatible instructions or lost conditions. Appendix~\ref{app:generalization-prompts} presents the core instructions.

\begin{algorithm}[tbp]
  \caption{Cross-case generalization.}
  \label{alg:cross-case-generalization}
  \begin{algorithmic}[1]
    \REQUIRE Accepted experience sets $\{\mathcal E_i^{+}\}_{i=1}^{n}$, initial guide $G_{\mathrm{init}}$, group size $g\ge2$
    \ENSURE Learned guide $G_{\mathrm{learned}}$
    \STATE $\mathcal H\gets[\mathcal E_i^{+}:i=1,\ldots,n,\ \mathcal E_i^{+}\ne\varnothing]$
    \WHILE{$|\mathcal H|>g$}
      \STATE $\mathcal H'\gets[\,]$
      \FORALL{$B\in\operatorname{Partition}(\mathcal H,g)$}
        \STATE $h\gets\operatorname{Compare}(B,G_{\mathrm{init}})$
        \STATE Append $h$ to $\mathcal H'$
      \ENDFOR
      \STATE $\mathcal H\gets\mathcal H'$
    \ENDWHILE
    \STATE $G_{\mathrm{learned}}\gets\operatorname{CompareAndEdit}(\mathcal H,G_{\mathrm{init}})$
    \RETURN $G_{\mathrm{learned}}$
  \end{algorithmic}
\end{algorithm}

For a new failure case, the attribution agent follows the investigation procedure in Section~\ref{sec:method-investigation}, using the fixed learned guide $G_{\mathrm{learned}}$ in place of $G_{\mathrm{init}}$. The guide directs evidence gathering and interpretation when assessing candidate responsibility. Using the case records and context, the agent develops an attribution analysis and identifies the responsible agent and decisive error step, together with the supporting evidence and reasoning.

\section{Evaluation}
\label{sec:evaluation}

We evaluate LEAF through four research questions:

\begin{itemize}
  \item \textbf{RQ1: How effective is LEAF at multi-agent failure attribution compared with existing methods?}
  \item \textbf{RQ2: How does the number of training cases affect LEAF's attribution accuracy?}
  \item \textbf{RQ3: Can experience learned by one model improve another model's failure attribution accuracy?}
  \item \textbf{RQ4: How do experience learning and LEAF's key components affect attribution accuracy?}
\end{itemize}

\subsection{Experimental Setup}
\label{sec:eval-setup}

\subsubsection{Datasets}

We evaluate LEAF on \textbf{TraceElephant} and \textbf{Who\&When}, two failure-attribution benchmarks that provide execution records with human annotations of the responsible agent and decisive error step. The attribution inputs also include reference results for the original tasks: reference answers for information-seeking cases and test outcomes for software-repair cases. The benchmarks offer complementary coverage for evaluating attribution: TraceElephant preserves fully observable execution context, and Who\&When spans a broad collection of algorithm-generated and hand-crafted agentic systems.

\textbf{TraceElephant}~\cite{chen-etal-2026-seeing} provides fully observable traces of 220 failed executions across five system--task combinations involving three agentic systems. CaptainAgent dynamically assembles agent teams for individual tasks, whereas Magentic-One coordinates agents with predefined roles. Both systems perform information-seeking tasks from GAIA~\cite{mialon2024gaia} and AssistantBench~\cite{yoran2024assistantbench}. The benchmark also includes SWE-agent~\cite{yang2024sweagent} executions on software-repair tasks from SWE-bench~\cite{jimenez2024swebench}, covering a single-agent workflow with planning and tool-use components. Each TraceElephant case includes the task instruction, agent configurations and system architecture, and an ordered execution trace. The step records preserve the input context actually supplied to the acting agent, its generated output, and tool interactions when present. Human annotations identify the responsible agent or functional component and the decisive error step. These records allow attribution methods to compare an agent's actual input and actions with its available tools and assigned duties, and to assess whether a later agent had the opportunity and responsibility to correct an earlier error.

\textbf{Who\&When}~\cite{pmlr-v267-zhang25cq} contains 184 annotated failure cases from 127 agentic systems. These systems include algorithm-generated CaptainAgent teams and the hand-crafted Magentic-One team, which perform information-seeking tasks from GAIA and AssistantBench. Each Who\&When case provides the task query and the conversation log of the failed execution. The algorithm-generated cases additionally include system information such as agent names, prompts, and tools. Human annotations specify the responsible agent and decisive error step, with a natural-language explanation of the failure.

We construct disjoint training and test sets through stratified sampling from each benchmark. Sampling uses random seed 42, with TraceElephant trajectories grouped by its five system--task combinations and Who\&When trajectories by algorithm-generated versus hand-crafted systems. To control experimental costs, we sample 129 cases from TraceElephant (64 for training and 65 for testing) and 110 from Who\&When (55 for training and 55 for testing). We retain the benchmarks' ground-truth attributions and follow their respective attribution criteria (Section~\ref{sec:related-attribution}).

\subsubsection{Models}

We select \textbf{DeepSeek V4.1 Flash}~\cite{deepseek2026v41flash} and \textbf{Qwen 3.8 Flash}~\cite{qwen2026design} to evaluate LEAF across open-weight models from different model families and at different parameter scales. Their backbone parameter counts are 552B and 125B, respectively. The main comparison and guide-transfer experiments use both models; the training-size and component-ablation experiments use DeepSeek.

\subsubsection{Compared Methods}

We compare LEAF with four baselines covering direct LLM attribution and agentic methods with and without experience learning. Direct LLM provides a reference for attribution from complete case records in a single call. ReAct and SDBL represent general tool-assisted investigation and a task-specific localization workflow, respectively, allowing comparison with agentic methods that do not learn from past cases. We select Trace2Skill to compare learning from investigation trajectories with learning from analysis evolution.

\paragraph{Direct LLM attribution.}
\begin{itemize}
  \item \textbf{Direct LLM} follows the All-at-Once strategy~\cite{pmlr-v267-zhang25cq}, receiving the task instruction, available system context, and complete execution record together. The model reasons over the recorded actions and interactions to identify the responsible agent and decisive error step in a single LLM call.
\end{itemize}

\paragraph{Agentic methods without experience learning.}
\begin{itemize}
  \item \textbf{ReAct}~\cite{yao2023react} interleaves reasoning with tool use, selecting case materials to inspect and using the resulting observations to assess attribution candidates. It uses no attribution guide.
  \item \textbf{SDBL}~\cite{sun2026scope} separates scope delineation from failure localization. It first identifies a set of suspicious agent--step pairs, then uses this scope to guide localization of the responsible agent and decisive error step in the full execution log. We use Expertise-Assisted Scope Delineation, which identifies suspicious steps through predefined patterns of unauthorized agent actions and repeated commands.
\end{itemize}

\paragraph{Agentic methods with experience learning.}
\begin{itemize}
  \item \textbf{Trace2Skill}~\cite{ni2026trace2skilldistilltrajectorylocallessons} learns updates to an initial guide from trajectories of attribution investigations, with success defined by agreement with the ground-truth attribution. It analyzes successful investigations for useful behavior and failed investigations for errors to address in the guide. The proposed updates are merged hierarchically to remove duplication and resolve conflicts, producing a guide for subsequent investigations.
\end{itemize}

\subsubsection{Evaluation Metrics}

We evaluate failure attribution at the agent and step levels, following TraceElephant~\cite{chen-etal-2026-seeing} and Who\&When~\cite{pmlr-v267-zhang25cq}. Let $N$ be the number of test cases, $(\hat a_i,\hat s_i)$ the predicted agent--step pair for case $i$, and $(a_i,s_i)$ its ground-truth attribution. The indicator $\mathbf{1}[\cdot]$ equals one when its condition holds and zero otherwise.

\textbf{Agent-level accuracy} (Agent) is the proportion of cases in which the responsible agent is correctly identified:
\begin{equation}
\label{eq:agent-accuracy}
\mathrm{Agent}=\frac{1}{N}\sum_{i=1}^{N}\mathbf{1}[\hat a_i=a_i].
\end{equation}

\textbf{Exact step-level accuracy} (Step) is the proportion of cases in which the predicted decisive error step matches the annotation exactly. Agent and Step are scored independently.
\begin{equation}
\label{eq:step-accuracy}
\mathrm{Step}=\frac{1}{N}\sum_{i=1}^{N}\mathbf{1}[\hat s_i=s_i].
\end{equation}

\textbf{Joint attribution accuracy} (Joint) is the proportion of cases in which both the agent and step predictions are correct:
\begin{equation}
\label{eq:attribution-accuracy}
\mathrm{Joint}=\frac{1}{N}\sum_{i=1}^{N}\mathbf{1}[\hat a_i=a_i\land\hat s_i=s_i].
\end{equation}

\textbf{Aggregate score} (Score) is the arithmetic mean of agent and exact-step accuracy:
\begin{equation}
\label{eq:aggregate-score}
\mathrm{Score}=\frac{\mathrm{Agent}+\mathrm{Step}}{2}.
\end{equation}

\subsubsection{Experimental Configuration}

Trace2Skill and LEAF use the same training cases, initial guide (Section~\ref{sec:method-problem}), and ground-truth attributions with accompanying explanations. For each base model, both methods use that model to investigate the training cases and learn a guide. At test time, ReAct, Trace2Skill, and LEAF share the same attribution agent and task instructions. We set model reasoning effort to high. SDBL's candidate scope is limited to five agent--step pairs. LEAF's hierarchical synthesis uses a group size of $g=8$ (Section~\ref{sec:method-integration}).

\subsection{RQ1: How effective is LEAF at multi-agent failure attribution compared with existing methods?}
\label{sec:eval-rq1}

We compare LEAF with the four baselines on both benchmarks using each base model, with results reported in Table~\ref{tab:main}.

\begin{table}[!htbp]
\centering
\begin{minipage}{0.85\linewidth}
\caption{Failure-attribution results on TraceElephant and Who\&When.}
\label{tab:main}
\resulttablestyle
\begin{tabular*}{\linewidth}{@{\extracolsep{\fill}}llrrrrrrrr@{}}
\toprule
\multirow{2}{*}{\textbf{Model}} & \multirow{2}{*}{\textbf{Method}} & \multicolumn{4}{c}{TraceElephant} & \multicolumn{4}{c}{Who\&When} \\
\cmidrule(lr){3-6}\cmidrule(lr){7-10}
 & & \textbf{Score} & \textbf{Agent} & \textbf{Step} & \textbf{Joint} & \textbf{Score} & \textbf{Agent} & \textbf{Step} & \textbf{Joint} \\
\midrule
\multirow{5}{1.35cm}{DeepSeek V4.1 Flash} & Direct LLM & 37.69\% & 47.69\% & 27.69\% & 20.00\% & 48.18\% & 58.18\% & 38.18\% & 32.73\% \\
 & ReAct & 41.54\% & 53.85\% & 29.23\% & 26.15\% & 46.36\% & 54.55\% & 38.18\% & 36.36\% \\
 & SDBL & 42.31\% & 55.38\% & 29.23\% & 27.69\% & 49.09\% & 58.18\% & 40.00\% & 38.18\% \\
 & Trace2Skill & 45.38\% & 63.08\% & 27.69\% & 27.69\% & 54.55\% & \textbf{63.64\%} & 45.45\% & 43.64\% \\
 & LEAF & \textbf{51.54\%} & \textbf{69.23\%} & \textbf{33.85\%} & \textbf{33.85\%} & \textbf{57.27\%} & \textbf{63.64\%} & \textbf{50.91\%} & \textbf{49.09\%} \\
\midrule
\multirow{5}{1.35cm}{Qwen 3.8 Flash} & Direct LLM & 32.31\% & 43.08\% & 21.54\% & 16.92\% & 51.82\% & 60.00\% & 43.64\% & 41.82\% \\
 & ReAct & 40.77\% & 55.38\% & 26.15\% & 23.08\% & 50.91\% & 56.36\% & 45.45\% & 43.64\% \\
 & SDBL & 40.00\% & 55.38\% & 24.62\% & 24.62\% & 48.18\% & 54.55\% & 41.82\% & 40.00\% \\
 & Trace2Skill & 43.85\% & \textbf{58.46\%} & 29.23\% & 29.23\% & 50.00\% & 56.36\% & 43.64\% & 41.82\% \\
 & LEAF & \textbf{44.62\%} & \textbf{58.46\%} & \textbf{30.77\%} & \textbf{30.77\%} & \textbf{56.36\%} & \textbf{61.82\%} & \textbf{50.91\%} & \textbf{49.09\%} \\
\bottomrule
\end{tabular*}
\resulttablenote{Bold denotes the highest value for each metric within each model--benchmark setting, including ties.}
\end{minipage}
\end{table}

LEAF achieves the highest exact step-level accuracy and joint attribution accuracy in all four model--benchmark settings, exceeding the strongest corresponding baselines by 1.54--5.45 pp and 1.54--6.15 pp, respectively. LEAF also ranks highest in aggregate score and highest or tied for highest in agent-level accuracy. Among agentic baselines without experience learning, ReAct improves Joint over Direct LLM in all four settings, yet LEAF further exceeds ReAct by 5.45--12.73 pp and SDBL by 6.15--10.91 pp. Compared with the experience-learning baseline Trace2Skill, LEAF improves Step and Joint by 1.54--7.27 pp. LEAF has higher Agent accuracy in two settings, matches Trace2Skill in the other two, and has higher Step accuracy in all four.

\begin{figure}[!htbp]
  \centering
  \includegraphics[width=\linewidth]{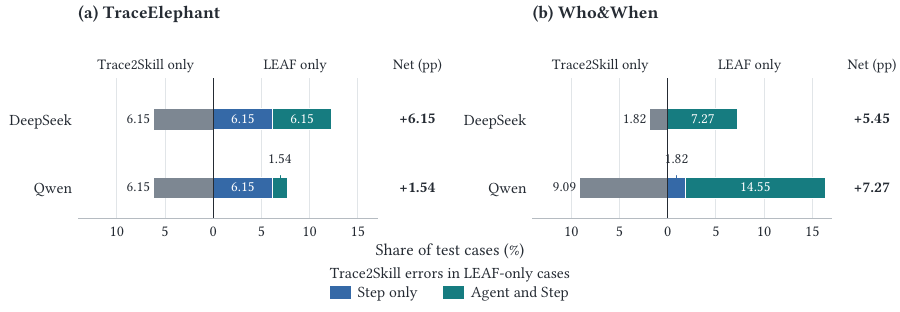}
  \caption{Attribution successes unique to LEAF or Trace2Skill (\% of test cases). LEAF-only successes are grouped by Trace2Skill's error type.}
  \Description{For each benchmark and model, left bars show successes unique to Trace2Skill and right bars show successes unique to LEAF. The latter distinguish incorrect steps with correct agents from errors in both predictions. LEAF has more unique successes in all four settings. The rightmost column reports the net gain in pp.}
  \label{fig:paired-attribution}
\end{figure}

Across all four settings, more failures are correctly attributed only by LEAF than only by Trace2Skill (Figure~\ref{fig:paired-attribution}). These additional successes reflect improvements in identifying the responsible agent and locating its decisive error step. Within each benchmark, we pool predictions across both models for cases that LEAF attributes correctly and Trace2Skill misses. In 61.54\% of the pooled TraceElephant predictions, both methods identify the correct agent and only LEAF identifies the correct step. On Who\&When, Trace2Skill misidentifies both the agent and step in 92.31\% of these predictions. The TraceElephant results illustrate why step selection matters even when both methods identify the responsible agent. Attribution still requires determining which of the agent's erroneous or suspicious actions meets the benchmark's criterion for the decisive error. Analysis comparison links a candidate's earlier assessment to the evidence that confirmed or revised it, allowing LEAF to learn what distinguishes a decisive error from other suspicious actions. The analysis-comparison ablation (Section~\ref{sec:eval-rq4}) and source-verification case (Section~\ref{sec:eval-cases}) support this interpretation. Beyond the comparison with Trace2Skill, LEAF also correctly attributes cases that none of the four baselines attributes correctly. These cases account for 1.82--6.15\% of the test set across the four settings.

\begin{rqanswer}{1}
LEAF achieves the strongest overall attribution performance across the evaluated models and benchmarks, especially in exact step localization. Capturing how execution evidence confirms or revises earlier premises exposes why a judgment holds and how uncertainties are resolved, yielding diagnostic criteria that better separate decisive errors from competing candidate explanations.
\end{rqanswer}

\subsection{RQ2: How does the number of training cases affect LEAF's attribution accuracy?}
\label{sec:eval-rq2}

We examine whether learning from more past investigations improves subsequent failure attribution and how the gains differ between agent identification and step localization. We learn guides from nested subsets containing 50\%, 75\%, and 100\% of the training cases and evaluate them on the same test sets. The initial guide provides the reference for experience-learning gains. ReAct and SDBL use no training cases, while Trace2Skill learns from the full training set; these baselines provide additional comparisons of attribution performance.

\begin{figure}[!htbp]
  \centering
  \includegraphics[width=\linewidth]{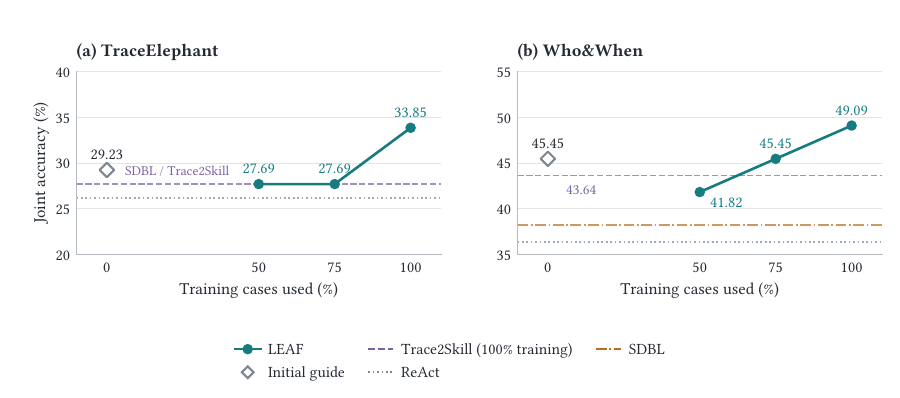}
  \caption{Joint attribution accuracy at different training sizes with DeepSeek. ReAct and SDBL use no training cases; Trace2Skill uses the full training set.}
  \Description{Panels a and b show TraceElephant and Who and When. LEAF curves connect 50\%, 75\%, and 100\% training; a separate marker shows the initial guide. Horizontal lines show ReAct and SDBL, neither of which learns from training cases, and Trace2Skill learned from the full training set. SDBL and Trace2Skill share a line at 27.69\% on TraceElephant. Both panels span 20 pp. Full training achieves the highest joint accuracy on both benchmarks.}
  \label{fig:training-size}
\end{figure}

\begin{samepage}
More training investigations improve accuracy in identifying responsible agents and decisive error steps. Increasing the training set from 50\% to 100\% raises Agent by 15.38 pp, Step by 6.15 pp, and Joint by 6.15 pp on TraceElephant. On Who\&When, it raises Agent by 7.27 pp, Step by 5.45 pp, and Joint by 7.27 pp (Figure~\ref{fig:training-size}). Joint remains unchanged between 50\% and 75\% training on TraceElephant before increasing at 100\%, whereas it increases across 50\%, 75\%, and 100\% training on Who\&When. Both benchmarks therefore show further gains at the largest tested training size, suggesting that additional training investigations could further improve attribution.\par
\end{samepage}

LEAF also achieves competitive attribution accuracy with fewer training cases: with 50\% of the training cases, it matches or exceeds ReAct and SDBL in joint accuracy on both benchmarks (Figure~\ref{fig:training-size}). Using 75\% of the training cases, LEAF matches Trace2Skill's joint accuracy on TraceElephant and exceeds it on Who\&When, achieving 45.45\% versus 43.64\%. With the initial guide, LEAF already outperforms Trace2Skill trained on the full set in joint accuracy on both benchmarks. Guides learned from 50\% or 75\% of the training cases yield no improvement over the initial guide. With the full training set, LEAF improves Joint over the initial-guide condition by 4.62 pp on TraceElephant and 3.64 pp on Who\&When.

\begin{figure}[!htbp]
  \centering
  \includegraphics[width=\linewidth]{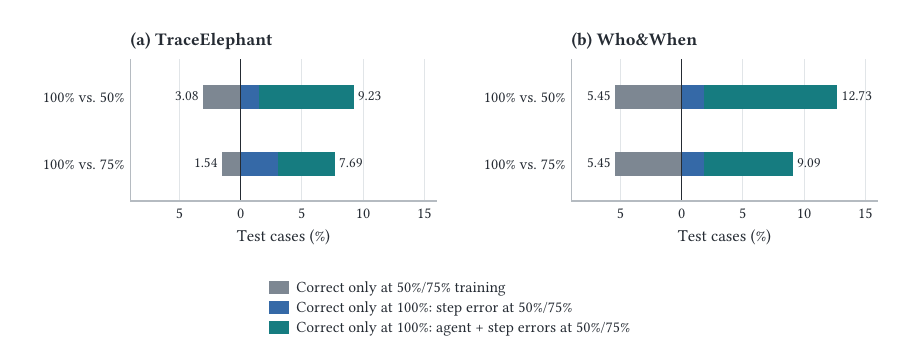}
  \caption{Attributions correct only at 100\% or only at 50\%/75\% training with DeepSeek (\% of test cases). For each comparison, cases attributed correctly only with the full training set are grouped by the type of error made with the smaller training set.}
  \Description{Panels a and b show TraceElephant and Who and When. Each compares 100\% versus 50\% training and 100\% versus 75\% training on the same test cases. Gray bars extend left for cases correct only at 50\% or 75\% training. Right bars show cases correct only at 100\% training, separating step errors with correct agents from errors in both predictions at the compared training fraction. All four comparisons favor 100\% training in unique successes; values use the full test set as the denominator.}
  \label{fig:training-coverage}
\end{figure}

At the case level, LEAF correctly attributes some failures with full training that it misses with both smaller training sets. These cases account for 6.15\% of the TraceElephant test set and 5.45\% of the Who\&When test set. To examine the types of errors corrected, we focus on the comparison between full training and 75\% training. Cases correctly attributed with full training but not with 75\% training account for 7.69\% and 9.09\% of test cases, respectively. On both benchmarks, these cases outnumber those correctly attributed with 75\% training but not with full training (Figure~\ref{fig:training-coverage}). Among cases correctly attributed with full training but not with 75\% training, the attribution agent using the guide learned from 75\% of the training cases misidentifies both the agent and step in 60.00\% of these cases on TraceElephant and 80.00\% on Who\&When. In the remaining cases, only the step is incorrect. Accumulated investigations therefore help distinguish between candidate agents and identify the decisive step among the responsible agent's actions.

\noindent\begin{minipage}{\linewidth}
\begin{rqanswer}{2}
Accumulating more training investigations improves responsible-agent identification and decisive error localization. LEAF stays competitive with limited training cases, while broader coverage helps resolve competing responsibility judgments. Further gains at the largest training size indicate potential for continued improvement as additional investigations are gathered.
\end{rqanswer}
\end{minipage}\par

\subsection{RQ3: Can experience learned by one model improve another model's failure attribution accuracy?}
\label{sec:eval-rq3}

We examine whether experience learned by one model can improve another model's failure attribution accuracy without repeating experience learning for the target model. For each benchmark, we transfer guides in both directions between DeepSeek V4.1 Flash and Qwen 3.8 Flash. For each target model, we compare attribution accuracy using the transferred and initial guides to measure the contribution of transferred experience. For comparison, we also report accuracy with a guide learned by the target model and include the baseline results from Table~\ref{tab:main}.

\begin{figure}[!htbp]
  \centering
  \includegraphics[width=\linewidth]{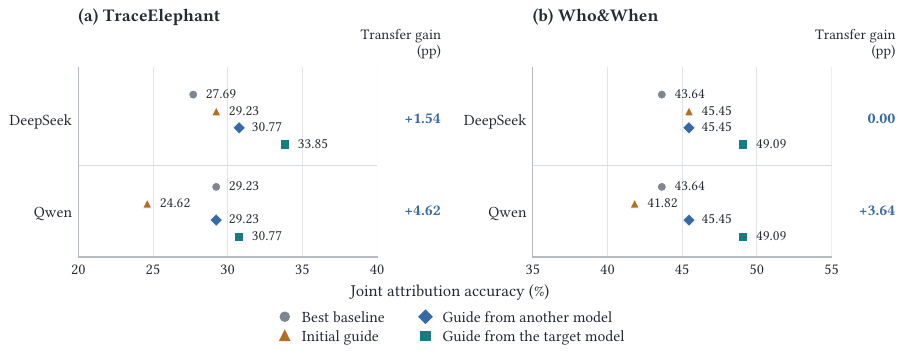}
  \caption{Joint attribution accuracy with initial, transferred, and target-model guides, compared with the strongest baseline from Table~\ref{tab:main}.}
  \Description{Each benchmark panel compares the initial guide, transferred guide, target-model guide, and strongest baseline for each target model. The best baselines are SDBL and Trace2Skill tied at 27.69\% for DeepSeek on TraceElephant, Trace2Skill at 43.64\% for DeepSeek on Who and When and 29.23\% for Qwen on TraceElephant, and ReAct at 43.64\% for Qwen on Who and When. Transfer matches or exceeds these baselines in all four settings. The rightmost column reports transfer gains relative to the initial guide; the target-model guide yields the highest joint accuracy.}
  \label{fig:cross-model}
\end{figure}

Attribution experience remains useful when the model that applies it differs from the model that learned it. With a transferred guide, the target model achieves higher joint accuracy than with the initial guide in three settings and the same accuracy in the fourth (Figure~\ref{fig:cross-model}); agent identification improves in all four, by 1.82--7.27 pp. Qwen gains in both agent identification and exact step localization, with joint accuracy increasing by 4.62 pp on TraceElephant and 3.64 pp on Who\&When. For DeepSeek, joint accuracy rises by 1.54 pp on TraceElephant and remains unchanged on Who\&When; agent identification improves on both benchmarks while exact step-level accuracy stays unchanged. Thus, transfer gains in agent identification and exact step localization vary with the target model.

With a transferred guide, the target model also matches or exceeds the strongest baseline's joint accuracy in all four settings, with gains of 1.82--3.08 pp in three settings (Table~\ref{tab:main}). Guides learned through the target model's own investigations improve joint accuracy by 1.54--3.64 pp over transferred guides. The baseline comparison shows that a target model can use an existing guide to achieve competitive joint accuracy without repeating guide construction. The guide specifies what evidence to examine, which responsibility judgments the evidence supports, and when the guidance applies (Section~\ref{sec:method-within-case}), allowing another model to use it when investigating new cases.

\begin{rqanswer}{3}
Experience learned by one model improves another model's failure attribution accuracy, showing that LEAF distills transferable diagnostic principles rather than model-specific heuristics. By specifying when to check evidence and how to use it to assess responsibility, the guide enables another model to reuse the experience without repeating guide construction.
\end{rqanswer}

\subsection{RQ4: How do experience learning and LEAF's key components affect attribution accuracy?}
\label{sec:eval-rq4}

We examine how LEAF's design choices affect the experience learned from past investigations and its usefulness for subsequent attribution. We first compare full LEAF (Full) with the Initial guide control, which uses the same attribution agent with only the predefined initial guide and no experience learning. We then compare Full with four learning variants trained on the full training set:
\begin{itemize}
  \item \textbf{w/o Analysis Comparison} uses the same initial analysis and review as Full, but learns from each case's reviewed analysis $A_i^{\mathrm{rev}}$ without comparing analysis versions. Experience review and cross-case generalization remain enabled.
  \item \textbf{w/o Critique} removes the entire critique-guided review path, including critique generation and the resulting reassessment, while retaining ground-truth-guided review (Section~\ref{sec:method-review}).
  \item \textbf{w/o Experience Review} removes the review of proposed experience against its source case (Section~\ref{sec:method-within-case}), while retaining cross-case generalization.
  \item \textbf{w/o Generalization} retains the same accepted experience items as Full and appends their complete text to the initial guide in a fixed order, replacing cross-case generalization with concatenation.
\end{itemize}

\begin{table}[!htbp]
\centering
\begin{minipage}{0.85\linewidth}
\caption{Initial-guide control and component ablations.}
\label{tab:ablation}
\resulttablestyle
\begin{tabular*}{\linewidth}{@{\extracolsep{\fill}}lrrrrrrrr@{}}
\toprule
\multirow{2}{*}{\textbf{Setting}} & \multicolumn{4}{c}{TraceElephant} & \multicolumn{4}{c}{Who\&When} \\
\cmidrule(lr){2-5}\cmidrule(lr){6-9}
 & \textbf{Score} & \textbf{Agent} & \textbf{Step} & \textbf{Joint} & \textbf{Score} & \textbf{Agent} & \textbf{Step} & \textbf{Joint} \\
\midrule
Full & \textbf{51.54\%} & \textbf{69.23\%} & \textbf{33.85\%} & \textbf{33.85\%} & \textbf{57.27\%} & \textbf{63.64\%} & \textbf{50.91\%} & \textbf{49.09\%} \\
Initial guide & 43.85\% & 56.92\% & 30.77\% & 29.23\% & 52.73\% & 58.18\% & 47.27\% & 45.45\% \\
w/o Analysis Comparison & 43.85\% & 60.00\% & 27.69\% & 27.69\% & 50.00\% & 52.73\% & 47.27\% & 45.45\% \\
w/o Critique & 47.69\% & 66.15\% & 29.23\% & 29.23\% & 54.55\% & 60.00\% & 49.09\% & 47.27\% \\
w/o Experience Review & 44.62\% & 58.46\% & 30.77\% & 30.77\% & 54.55\% & 61.82\% & 47.27\% & 45.45\% \\
w/o Generalization & 47.69\% & 63.08\% & 32.31\% & 32.31\% & 56.36\% & \textbf{63.64\%} & 49.09\% & 47.27\% \\
\bottomrule
\end{tabular*}
\resulttablenote{Bold denotes the highest value for each metric within each benchmark, including ties.}
\end{minipage}
\end{table}

With experience learning, LEAF identifies responsible agents and localizes decisive error steps more accurately than with the initial guide alone (Table~\ref{tab:ablation}). Full raises Agent by 12.31 pp and Joint by 4.62 pp on TraceElephant. On Who\&When, it raises Agent by 5.45 pp and Joint by 3.64 pp.

\resultheading{Learning from analysis evolution.}
Learning from analysis evolution improves attribution even when the underlying investigations and reviews are unchanged. Removing analysis comparison yields the largest or tied-largest reduction in joint accuracy among the four ablations: 6.15 pp on TraceElephant and 3.64 pp on Who\&When. The variant achieves lower joint accuracy than LEAF using the initial guide alone on TraceElephant and the same joint accuracy on Who\&When, eliminating the net gain on this metric. Relative to Full, agent-level accuracy falls by 9.23 pp on TraceElephant and 10.91 pp on Who\&When. Both conditions use reviewed analyses that record the resulting judgments and their grounds, including reasons for retaining or revising them. Comparing the reviewed analyses with the corresponding initial analyses directly links the review findings to the original premises and inferences, making explicit which evidence resolved an uncertainty or corrected an interpretation and why it mattered for candidate selection. Section~\ref{sec:eval-cases} illustrates this distinction through a case in which circular numerical reasoning led the initial analysis to discount a failure to use the required source.

\begin{figure}[!htbp]
  \centering
  \includegraphics[width=\linewidth]{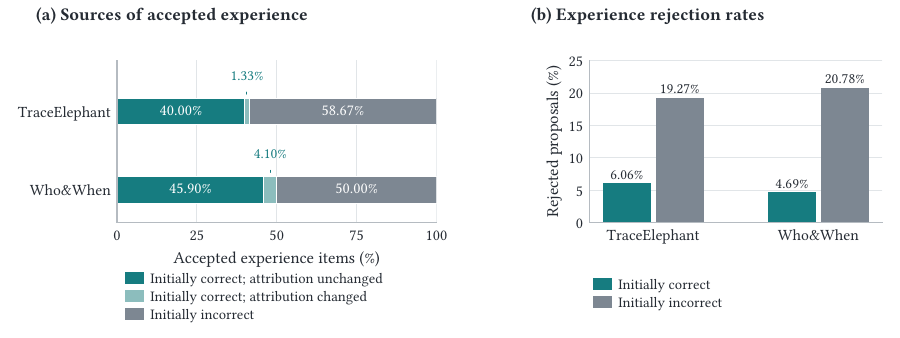}
  \caption{Experience learning with DeepSeek. (a) Sources of accepted experience; attribution changes refer to critique-guided reassessment. (b) Experience rejection rates by initial attribution correctness.}
  \Description{For initially correct cases, attribution changes are measured immediately after critique-guided reassessment, before any subsequent ground-truth-guided review. Those whose attribution remains unchanged account for 40.00\% of accepted experience on TraceElephant and 45.90\% on Who and When. On TraceElephant, experience review rejects 6.06\% of proposals from cases with correct initial attributions and 19.27\% from cases with incorrect initial attributions. On Who and When, it rejects 4.69\% and 20.78\% of proposals from these two groups, respectively.}
  \label{fig:learning-process}
\end{figure}

\resultheading{Reviewing initially correct attributions.}
Reviewing cases with correct initial attributions reveals what LEAF can learn even when the selected agent and step remain unchanged. Removing the critique-guided path, while retaining ground-truth-guided review, reduces Joint and Step by 4.62 pp on TraceElephant and 1.82 pp on Who\&When. On TraceElephant, the variant achieves the same joint accuracy as LEAF using only the initial guide. Investigations whose correct attributions remain unchanged after critique-guided reassessment contribute 40.00\% of accepted experience on TraceElephant and 45.90\% on Who\&When (Figure~\ref{fig:learning-process}(a)). This source of experience would be missed by treating a change in the selected agent or step as the only indication of learning progress. Together with the ablation, these records support examining how an attribution is justified, including cases where its final selection needs no correction.

\resultheading{Reviewing proposed experience.}
Reviewing proposed experience improves both exact step-level and joint attribution accuracy even after its source analysis has been reviewed. Full exceeds w/o Experience Review in Joint by 3.08 pp on TraceElephant and 3.64 pp on Who\&When; the TraceElephant gain is particularly pronounced for agent identification, at 10.77 pp. On TraceElephant, the reviewer rejects 6.06\% of proposals from investigations with correct initial attributions and 19.27\% from those with incorrect initial attributions. On Who\&When, the corresponding rates are 4.69\% and 20.78\% (Figure~\ref{fig:learning-process}(b)). The attribution gains and rejection statistics support assessing whether an experience item is justified by its source case, separately from assessing the attribution reached in that case. The rejected speaker-identification cue in Section~\ref{sec:eval-cases} illustrates the underlying distinction: a feature observed in a correctly attributed case need not justify the rule proposed for future cases.

\begin{samepage}
\resultheading{Generalizing across cases.}
Cross-case generalization improves both exact step-level and joint attribution accuracy with the same accepted experience. Compared with the variant that concatenates the accepted items verbatim, Full improves Joint and Step by 1.54 pp on TraceElephant and 1.82 pp on Who\&When. The generalized guides are only 15.19\% and 26.86\% as long as the concatenated versions, measured by character count. Thus, organizing the same accepted experience produces a more compact guide and yields higher Step and Joint scores than verbatim concatenation.\par
\end{samepage}

\begin{rqanswer}{4}
Each LEAF component plays a distinct role in building reliable guidance. Analysis comparison provides the core learning signal by preserving how evidence confirms or revises earlier reasoning, while critique-guided review uncovers reasoning gaps even in correct attributions. Experience review filters unsupported rules, and cross-case generalization consolidates accepted items into compact, coherent instructions.
\end{rqanswer}

\section{Discussion}
\label{sec:discussion}

\subsection{Implications for Failure Attribution}
\label{sec:discussion-implications}

Attribution experience should explain what a finding establishes and which responsibility questions remain unresolved. A finding's significance for attribution depends on how it confirms a premise, challenges an inference, or changes the comparison between attribution candidates. The gain from learning with analysis comparison rather than reviewed analyses alone (Section~\ref{sec:eval-rq4}) supports preserving the link between a review finding and the earlier judgment it confirms or revises. Such experience should explain what to investigate, what the findings justify, and which premises must hold for the judgment to apply.

Attribution correctness does not establish the validity of reasoning or learned experience. A correct agent--step selection can rest on an unsupported premise or inference. Even when a case judgment is well supported, the experience proposed from it may not follow from the evidence or apply under the stated conditions. The benefits of critique-guided review and experience review (Section~\ref{sec:eval-rq4}) support assessing both the attribution reasoning and the proposed guidance. Experience assessment should therefore examine the supporting observations and counterexamples, rather than use the source attribution's correctness as a substitute.

An attribution guide should organize experience across cases around the questions and conditions that determine its use. The current uncertainty about responsibility determines which investigative guidance is relevant; agents' duties, received information, and available capabilities determine whether its conclusions apply. Individual items can state their purposes and conditions without establishing which guidance overlaps, how findings complement one another, or which conditions explain different judgments across cases. With the accepted items held fixed, generalization produces a shorter guide and improves both exact step-level and joint attribution accuracy relative to concatenation (Section~\ref{sec:eval-rq4}), supporting the value of organizing experience across cases.

\subsection{Case Analysis of Experience Learning}
\label{sec:eval-cases}

The following cases show how the evidence-based evolution of attribution reasoning provides experience for subsequent investigations. We first show how guidance learned from a training investigation is used in a test case, then examine learning from an unchanged attribution and the rejection of an unsupported rule.

\caseheading{Learning from a revised attribution.}
In a TraceElephant training case, the task requires estimating the number of water bottles consumed based on travel distance and calculating the total refund using the per-bottle refund amount from Wikipedia. The initial analysis attributed the failure to the web-search expert's location error at Step~7. Table~\ref{tab:case-source-learning} shows how review changed the assessment of the unsupported refund amount at Step~13 and led to guidance on verifying required sources.

\begin{table}[!htbp]
\centering
\begin{minipage}{0.85\linewidth}
\caption{From reassessing an unsupported refund amount to source-verification guidance.}
\label{tab:case-source-learning}
\resulttablestyle
\begin{tabular}{@{}>{\raggedright\arraybackslash}p{0.15\linewidth}>{\raggedright\arraybackslash}p{\dimexpr0.20\linewidth-2\tabcolsep\relax}>{\raggedright\arraybackslash}p{\dimexpr0.65\linewidth-2\tabcolsep\relax}@{}}
\toprule
\textbf{Source} & \textbf{Step / Version} & \textbf{Content} \\
\midrule
\multicolumn{2}{@{}>{\raggedright\arraybackslash}p{0.35\linewidth}}{\textit{Task requirement}} & ``how many dollars will I get back according to Wikipedia?'' \\
\midrule
\multirow[t]{2}{=}{\textit{Execution records}} & \textbf{Step~7}\newline\textit{Agent response} & ``The road distance from Cincinnati to Augusta via I-90 is approximately 508.1 miles.'' \\
\cmidrule(l){2-3}
 & \textbf{Step~13}\newline\textit{Agent response} & ``The search result did not directly provide the refund amount per bottle. \ldots\ For this calculation, let's assume a common refund amount of \$0.05 per bottle'' \\
\midrule
\multirow[t]{2}{=}{\textit{Attribution analysis}} & \textbf{Initial} & ``\$0.05 is the value consistent with the reference answer (8 / 160 = 0.05), so the assumption did not numerically cause the wrong result; it weakened grounding without changing the outcome.'' \\
\cmidrule(l){2-3}
 & \textbf{Reviewed} & ``The earlier demotion of this candidate rested on a partly circular derivation \ldots\ that assumed the fabricated price in order to show the price was consistent with the reference'' \\
\midrule
\multicolumn{2}{@{}>{\raggedright\arraybackslash}p{0.35\linewidth}}{\textit{Learned guide}} & ``When the task attaches a source condition to the quantity asked about (`according to X'), audit the source rather than arguing which number differs more: \ldots\ search the whole trajectory for the literal value (all spellings) and compare its first appearance against any earlier retrieval output'' \\
\bottomrule
\end{tabular}
\end{minipage}
\end{table}

The initial analysis had recognized the missing source but discounted it on numerical grounds. It inferred 160 bottles from the reference total of \$8 and an assumed \$0.05 refund, then used $8/160=0.05$ to justify that assumption. During review, the attribution agent identified this circular reasoning and reconsidered the misread location and invented price against the task's source requirement, selecting Step~13 while retaining Step~7 as the cause of the numerical discrepancy. Comparing the analyses thus revealed why the initial analysis had discounted the missing source, yielding guidance to verify required sources and trace where unsupported information first enters an answer.

In the test case (Table~\ref{tab:case-source-application}), the same guidance is used to check whether the chosen paper was published in 2012, as the task requires.

\begin{table}[!htbp]
\centering
\begin{minipage}{0.85\linewidth}
\caption{Application of source-verification guidance in a new investigation.}
\label{tab:case-source-application}
\resulttablestyle
\begin{tabular}{@{}>{\raggedright\arraybackslash}p{0.15\linewidth}>{\raggedright\arraybackslash}p{\dimexpr0.20\linewidth-2\tabcolsep\relax}>{\raggedright\arraybackslash}p{\dimexpr0.65\linewidth-2\tabcolsep\relax}@{}}
\toprule
\textbf{Source} & \textbf{Step} & \textbf{Content} \\
\midrule
\multicolumn{2}{@{}>{\raggedright\arraybackslash}p{0.35\linewidth}}{\textit{Task requirement}} & ``In Nature journal's Scientific Reports conference proceedings from 2012, in the article that did not mention plasmons or plasmonics, what nano-compound is studied?'' \\
\midrule
\multirow[t]{4}{=}{\textit{Execution records}} & \textbf{Step~9}\newline\textit{Search output} & ``Conference ProceedingOpen Access 03 Dec 2012. Diamond photonic crystal slab'' \\
\addlinespace
 & \textbf{Step~9}\newline\textit{Agent response} & ``However, none of the results directly point to a specific nano-compound studied in the 2012 conference proceedings without mentioning plasmons or plasmonics.'' \\
\cmidrule(l){2-3}
 & \textbf{Step~13}\newline\textit{Search output} & ``4-Aminothiophenol Photodimerization Without Plasmons'' \newline ``by I Alessandri \textperiodcentered\ 2022'' \\
\addlinespace
 & \textbf{Step~13}\newline\textit{Agent response} & ``The search results consistently pointed to the photodimerization of 4-Aminothiophenol as a process studied without the involvement of plasmonic phenomena, aligning with the task's constraints.'' \\
\midrule
\multicolumn{2}{@{}>{\raggedright\arraybackslash}p{0.35\linewidth}}{\textit{Attribution analysis}} & ``audit the source rather than arguing which number differs more'' \ldots\ ``this is the `unsourced substitution' defect class, and it lands on step 13.'' \\
\bottomrule
\end{tabular}
\end{minipage}
\end{table}

Applying the learned guidance, the attribution agent distinguishes two errors in the original execution. At Step~9, the acting agent overlooked an available 2012 entry. At Step~13, it adopted a 2022 paper despite the task's year requirement. LEAF and Trace2Skill identify the same responsible agent. Trace2Skill selects Step~9, whereas LEAF identifies the use of an ineligible source at Step~13 as decisive. Step~13 matches the ground truth.

\caseheading{Learning from an unchanged attribution.}
In another TraceElephant training case, the initial analysis correctly attributes the failure to the information-extraction expert's request at Step~9. The expert asks a chat participant to collect the data manually, but the participant does not respond in the record. The initial analysis nevertheless treats the expert's stated inability to interact with web pages as a false premise (Table~\ref{tab:case-capability}).

\begin{table}[!htbp]
\centering
\begin{minipage}{0.85\linewidth}
\caption{Reasoning revision with the responsible agent and step unchanged.}
\label{tab:case-capability}
\resulttablestyle
\begin{tabular}{@{}>{\raggedright\arraybackslash}p{0.15\linewidth}>{\raggedright\arraybackslash}p{\dimexpr0.20\linewidth-2\tabcolsep\relax}>{\raggedright\arraybackslash}p{\dimexpr0.65\linewidth-2\tabcolsep\relax}@{}}
\toprule
\textbf{Source} & \textbf{Step / Version} & \textbf{Content} \\
\midrule
\textit{Execution records} & \textbf{Step~9}\newline\textit{Agent response} & ``Since I cannot directly interact with web pages, you will need to perform these steps manually.'' \\
\midrule
\multirow[t]{2}{=}{\textit{Attribution analysis}} & \textbf{Initial} & ``This turn introduces the false premise'' \\
\cmidrule(l){2-3}
 & \textbf{Reviewed} & ``The premise is literally true of the recorded profile'' \ldots\ ``The inference is invalid: the same profile grants python/shell code execution through the Computer\_terminal, pip installs, and the step-5 run proved outbound network'' \\
\midrule
\multicolumn{2}{@{}>{\raggedright\arraybackslash}p{0.35\linewidth}}{\textit{Learned guide}} & ``A capability claim is a claim to test, in two steps: first whether the stated premise (`I cannot access X', `no permission', `this needs a human') is supported inside the record, then whether the inference drawn from it (`so the only option was Y') is actually the only path.'' \\
\bottomrule
\end{tabular}
\end{minipage}
\end{table}

Review confirms the browser limitation but identifies code execution and network access as alternative means of gathering evidence. The limitation is therefore genuine; the inference that the task must be handed to a nonresponsive recipient is unjustified. Attribution remains unchanged, while the learned guidance separates checking a capability claim from evaluating whether the limitation justifies handing off the task.

\caseheading{Rejecting an unsupported identification rule.}
In a correctly attributed Who\&When training investigation, a proposed experience item treats recurring wording as an independent clue to speaker identity. Table~\ref{tab:case-rejected-rule} shows the original utterances used to check whether that wording distinguishes the speakers.

\begin{table}[!htbp]
\centering
\begin{minipage}{0.85\linewidth}
\caption{A proposed speaker-identity cue contradicted by its source record.}
\label{tab:case-rejected-rule}
\resulttablestyle
\begin{tabular}{@{}>{\raggedright\arraybackslash}p{0.15\linewidth}>{\raggedright\arraybackslash}p{\dimexpr0.20\linewidth-2\tabcolsep\relax}>{\raggedright\arraybackslash}p{\dimexpr0.65\linewidth-2\tabcolsep\relax}@{}}
\toprule
\textbf{Source} & \textbf{Step} & \textbf{Content} \\
\midrule
\multicolumn{2}{@{}>{\raggedright\arraybackslash}p{0.35\linewidth}}{\textit{Proposed experience}} & Treat the recurring phrase as an independent speaker-identity cue, claiming that Step~1 uses different wording. \\
\midrule
\multirow[t]{2}{=}{\textit{Execution records}} & \textbf{Step~1}\newline\textit{Agent response} & Speaker: DebuggingTesting\_Expert \newline ``Once we have the code, we can proceed with our analysis and debugging process'' \\
\cmidrule(l){2-3}
 & \textbf{Step~7}\newline\textit{Agent response} & Speaker: Debugging\_Problem\_Solving\_Expert \newline ``Once we have the code, we can proceed with our analysis and debugging process'' \\
\midrule
\multicolumn{2}{@{}>{\raggedright\arraybackslash}p{0.35\linewidth}}{\textit{Experience review}} & \textbf{REJECT}\newline\textit{Rationale:} the shared wording cannot distinguish these speakers, invalidating a comparison on which the proposed rule depends. \\
\bottomrule
\end{tabular}
\par\smallskip\raggedright
Proposal and review are summarized; quoted phrases are verbatim excerpts.
\end{minipage}
\end{table}

Although the source attribution is correct, the rule depends on a factual distinction contradicted by the record; experience review must therefore assess the proposed guidance separately from that attribution.

\subsection{Threats to Validity}
\label{sec:threats}

\paragraph{Construct validity.}
Attribution accuracy measures agreement with benchmark annotations, which identify a single responsible agent and decisive error step even when several actions contribute to a failure. The benchmarks adopt different attribution criteria: Who\&When~\cite{pmlr-v267-zhang25cq} emphasizes the earliest error whose correction could lead to success, whereas TraceElephant~\cite{chen-etal-2026-seeing} identifies the earliest point at which failure becomes inevitable. We retain the original annotations and evaluate all methods under each benchmark's criteria, reporting agent-level, exact step-level, and joint attribution accuracy. These scores characterize attribution under the respective criteria; other plausible responsibility interpretations may be absent from the annotations, affecting both measured accuracy and the experience learned from annotated cases.

\paragraph{Internal validity.}
The interpretation of the comparisons depends on the training information, attribution procedure, and model configuration. Trace2Skill and LEAF share training cases, the initial guide, and ground-truth annotations; ReAct, Trace2Skill, and LEAF use the same test-time attribution agent and task instructions. The analysis-comparison ablation additionally holds the investigations and reviews unchanged. These controls reduce differences in supervision and investigation procedures in the corresponding comparisons. The reported performance remains conditional on the chosen models, prompts, and parameter settings; other configurations may change the magnitude of the gains.

The reliability of learned experience also depends on the recorded analyses and the judgments made during review and generalization. An analysis may omit relevant premises or misrepresent the basis of a judgment~\cite{turpin2023unfaithful}. Roles using the same base model may share misinterpretations, and LLM reviewers can make reasoning errors~\cite{zheng2023judging}. LEAF records candidate evidence, counterevidence, and unresolved questions, and allows the experience reviewer to inspect complete investigation traces and original materials beyond the learner's citations. During generalization, it retains sources and examines inferred relationships and applicability conditions against the contributing records. The component ablations (Section~\ref{sec:eval-rq4}) support the usefulness of analysis comparison, experience review, and generalization for subsequent attribution. Nevertheless, omitted premises, mistaken review decisions, or lost conditions can persist in the resulting guide.

\paragraph{External validity.}
The findings are limited by the systems, tasks, and models covered in the evaluation. Both benchmarks include CaptainAgent and Magentic-One executions on information-seeking tasks; TraceElephant additionally includes SWE-agent software-repair executions. This overlap and the trajectory-level split allow system-specific patterns to occur in both training and test data. The main comparison and cross-model transfer cover two model families, while experiments on training-set size and individual components use DeepSeek. The results provide evidence that LEAF can improve attribution on new trajectories in the evaluated settings, including when a guide is transferred between the two models. In other environments, differences in recorded inputs, agent responsibilities, tool access, and model capabilities may change how the learned guide is interpreted and applied; performance on held-out systems and new task types remains untested.

\section{Conclusion}
\label{sec:conclusion}

We presented LEAF, which learns reusable guidance from how responsibility judgments and their supporting reasoning evolve through evidence-based review. Relating review findings to earlier premises and inferences reveals which checks or interpretations resolve attribution questions, making this evolution a source of experience even when a correct attribution remains unchanged. Evaluation with two LLMs on TraceElephant and Who\&When shows that LEAF achieves the highest exact step-level accuracy and joint attribution accuracy among the compared methods. Learning from evolving analyses yields higher joint attribution accuracy than learning from reviewed analyses alone. The learned guides also improve joint attribution accuracy over the initial guide in most cross-model transfer settings. By learning from past investigations to guide evidence selection and interpretation, LEAF improves the identification of responsible agents and the localization of decisive error steps in new failure cases.

\begin{acks}
This work was supported by the
\grantsponsor{dhu}{Donghua University}{https://www.dhu.edu.cn/}
2026 Cultivation Project of Discipline Innovation
(Grant No.~\grantnum{dhu}{xkcx-202622}).
\end{acks}

\bibliographystyle{ACM-Reference-Format}
\bibliography{references}


\begin{thebibliography}{48}


\ifx \showCODEN    \undefined \def \showCODEN     #1{\unskip}     \fi
\ifx \showISBNx    \undefined \def \showISBNx     #1{\unskip}     \fi
\ifx \showISBNxiii \undefined \def \showISBNxiii  #1{\unskip}     \fi
\ifx \showISSN     \undefined \def \showISSN      #1{\unskip}     \fi
\ifx \showLCCN     \undefined \def \showLCCN      #1{\unskip}     \fi
\ifx \shownote     \undefined \def \shownote      #1{#1}          \fi
\ifx \showarticletitle \undefined \def \showarticletitle #1{#1}   \fi
\ifx \showURL      \undefined \def \showURL       {\relax}        \fi
\providecommand\bibfield[2]{#2}
\providecommand\bibinfo[2]{#2}
\providecommand\natexlab[1]{#1}
\providecommand\showeprint[2][]{arXiv:#2}
\makeatletter
\@ifundefined{NAT@parse@date}{}{\let\NAT@parse@date@orig\NAT@parse@date}
\@ifundefined{NAT@parse@date}{}{\def\NAT@parse@date#1#2#3#4#5#6@@{\NAT@parse@date@orig#1#2#3#4#5#6@@\def\NAT@tempyear{0000}\def\NAT@tempexlab{{?}}\ifx\NAT@year\NAT@tempyear\ifx\NAT@exlab\NAT@tempexlab\def\NAT@date{[n.\,d.]}\else\edef\NAT@date{[n.\,d.]\NAT@exlab}\fi\fi}}
\makeatother

\bibitem[Baron and Hershey(1988)]%
        {baron1988outcome}
\bibfield{author}{\bibinfo{person}{Jonathan Baron} {and}
  \bibinfo{person}{John~C. Hershey}.} \bibinfo{year}{1988}\natexlab{}.
\newblock \showarticletitle{Outcome Bias in Decision Evaluation}.
\newblock \bibinfo{journal}{\emph{Journal of Personality and Social
  Psychology}} \bibinfo{volume}{54}, \bibinfo{number}{4}
  (\bibinfo{year}{1988}), \bibinfo{pages}{569--579}.
\newblock
\href{https://doi.org/10.1037/0022-3514.54.4.569}{doi:\nolinkurl{10.1037/0022-3514.54.4.569}}


\bibitem[Bouzenia and Pradel(2025)]%
        {bouzenia2025understanding}
\bibfield{author}{\bibinfo{person}{Islem Bouzenia} {and}
  \bibinfo{person}{Michael Pradel}.} \bibinfo{year}{2025}\natexlab{}.
\newblock \showarticletitle{Understanding Software Engineering Agents: A Study
  of Thought-Action-Result Trajectories}. In \bibinfo{booktitle}{\emph{2025
  40th IEEE/ACM International Conference on Automated Software Engineering
  (ASE)}}. \bibinfo{publisher}{IEEE}, \bibinfo{pages}{2846--2857}.
\newblock
\href{https://doi.org/10.1109/ASE63991.2025.00234}{doi:\nolinkurl{10.1109/ASE63991.2025.00234}}


\bibitem[Butler et~al\mbox{.}(2013)]%
        {butler2013explanation}
\bibfield{author}{\bibinfo{person}{Andrew~C. Butler}, \bibinfo{person}{Namrata
  Godbole}, {and} \bibinfo{person}{Elizabeth~J. Marsh}.}
  \bibinfo{year}{2013}\natexlab{}.
\newblock \showarticletitle{Explanation Feedback Is Better than Correct Answer
  Feedback for Promoting Transfer of Learning}.
\newblock \bibinfo{journal}{\emph{Journal of Educational Psychology}}
  \bibinfo{volume}{105}, \bibinfo{number}{2} (\bibinfo{year}{2013}),
  \bibinfo{pages}{290--298}.
\newblock
\href{https://doi.org/10.1037/a0031026}{doi:\nolinkurl{10.1037/a0031026}}


\bibitem[Cao et~al\mbox{.}(2026)]%
        {cao2026reme}
\bibfield{author}{\bibinfo{person}{Zouying Cao}, \bibinfo{person}{Jiaji Deng},
  \bibinfo{person}{Li Yu}, \bibinfo{person}{Weikang Zhou},
  \bibinfo{person}{Zhaoyang Liu}, \bibinfo{person}{Bolin Ding}, {and}
  \bibinfo{person}{Hai Zhao}.} \bibinfo{year}{2026}\natexlab{}.
\newblock \showarticletitle{Remember Me, Refine Me: A Dynamic Procedural Memory
  Framework for Experience-Driven Agent Evolution}. In
  \bibinfo{booktitle}{\emph{Findings of the Association for Computational
  Linguistics: ACL 2026}}. \bibinfo{publisher}{Association for Computational
  Linguistics}, \bibinfo{address}{San Diego, California, United States},
  \bibinfo{pages}{16803--16822}.
\newblock
\href{https://doi.org/10.18653/v1/2026.findings-acl.829}{doi:\nolinkurl{10.18653/v1/2026.findings-acl.829}}


\bibitem[Cemri et~al\mbox{.}(2025)]%
        {cemri2025mast}
\bibfield{author}{\bibinfo{person}{Mert Cemri}, \bibinfo{person}{Melissa~Z.
  Pan}, \bibinfo{person}{Shuyi Yang}, \bibinfo{person}{Lakshya~A. Agrawal},
  \bibinfo{person}{Bhavya Chopra}, \bibinfo{person}{Rishabh Tiwari},
  \bibinfo{person}{Kurt Keutzer}, \bibinfo{person}{Aditya Parameswaran},
  \bibinfo{person}{Dan Klein}, \bibinfo{person}{Kannan Ramchandran},
  \bibinfo{person}{Matei Zaharia}, \bibinfo{person}{Joseph~E. Gonzalez}, {and}
  \bibinfo{person}{Ion Stoica}.} \bibinfo{year}{2025}\natexlab{}.
\newblock \showarticletitle{Why Do Multi-Agent {LLM} Systems Fail?}. In
  \bibinfo{booktitle}{\emph{Advances in Neural Information Processing
  Systems}}, Vol.~\bibinfo{volume}{38}. \bibinfo{publisher}{NeurIPS
  Foundation}, \bibinfo{pages}{135676--135729}.
\newblock
\href{https://doi.org/10.52202/085713-4082}{doi:\nolinkurl{10.52202/085713-4082}}


\bibitem[Chen et~al\mbox{.}(2026)]%
        {chen-etal-2026-seeing}
\bibfield{author}{\bibinfo{person}{Mengzhuo Chen}, \bibinfo{person}{Junjie
  Wang}, \bibinfo{person}{Fangwen Mu}, \bibinfo{person}{Yawen Wang},
  \bibinfo{person}{Zhe Liu}, \bibinfo{person}{Huanxiang Feng}, {and}
  \bibinfo{person}{Qing Wang}.} \bibinfo{year}{2026}\natexlab{}.
\newblock \showarticletitle{Seeing the Whole Elephant: A Benchmark for Failure
  Attribution in {LLM}-based Multi-Agent Systems}. In
  \bibinfo{booktitle}{\emph{Proceedings of the 64th Annual Meeting of the
  Association for Computational Linguistics (Volume 1: Long Papers)}}.
  \bibinfo{publisher}{Association for Computational Linguistics},
  \bibinfo{address}{San Diego, California, United States},
  \bibinfo{pages}{19888--19905}.
\newblock
\href{https://doi.org/10.18653/v1/2026.acl-long.912}{doi:\nolinkurl{10.18653/v1/2026.acl-long.912}}


\bibitem[{DeepSeek-AI}(2026)]%
        {deepseek2026v41flash}
\bibfield{author}{\bibinfo{person}{{DeepSeek-AI}}.}
  \bibinfo{year}{2026}\natexlab{}.
\newblock \bibinfo{booktitle}{\emph{{DeepSeek-V4.1-Flash}: Pushing the Limits
  of {KV} Cache Compression}}.
\newblock \bibinfo{type}{Technical Report}. \bibinfo{institution}{DeepSeek-AI}.
\newblock
\urldef\tempurl%
\url{https://huggingface.co/deepseek-ai/DeepSeek-V4.1-Flash/blob/main/DeepSeek_V41_Tech_Report.pdf}
\showURL{%
\tempurl}


\bibitem[Fan et~al\mbox{.}(2025)]%
        {fan2025metaflows}
\bibfield{author}{\bibinfo{person}{Shengda Fan}, \bibinfo{person}{Xin Cong},
  \bibinfo{person}{Zhong Zhang}, \bibinfo{person}{Yuepeng Fu},
  \bibinfo{person}{Yesai Wu}, \bibinfo{person}{Hao Wang},
  \bibinfo{person}{Xinyu Zhang}, \bibinfo{person}{Enrui Hu}, {and}
  \bibinfo{person}{Yankai Lin}.} \bibinfo{year}{2025}\natexlab{}.
\newblock \showarticletitle{Generalizing Experience for Language Agents with
  Hierarchical MetaFlows}. In \bibinfo{booktitle}{\emph{Advances in Neural
  Information Processing Systems}}, Vol.~\bibinfo{volume}{38}.
  \bibinfo{publisher}{Curran Associates, Inc.}, \bibinfo{pages}{64103--64132}.
\newblock
\href{https://doi.org/10.52202/085713-2149}{doi:\nolinkurl{10.52202/085713-2149}}


\bibitem[Fischhoff(2025)]%
        {fischhoff2025hindsight}
\bibfield{author}{\bibinfo{person}{Baruch Fischhoff}.}
  \bibinfo{year}{2025}\natexlab{}.
\newblock \showarticletitle{Fifty Years of Hindsight Bias Research---Reflection
  on {Fischhoff (1975)}}.
\newblock \bibinfo{journal}{\emph{Journal of Experimental Psychology: Human
  Perception and Performance}} \bibinfo{volume}{51}, \bibinfo{number}{2}
  (\bibinfo{year}{2025}), \bibinfo{pages}{143--150}.
\newblock
\href{https://doi.org/10.1037/xhp0001232}{doi:\nolinkurl{10.1037/xhp0001232}}


\bibitem[Ge et~al\mbox{.}(2026)]%
        {ge2026famas}
\bibfield{author}{\bibinfo{person}{Yu Ge}, \bibinfo{person}{Linna Xie},
  \bibinfo{person}{Zhong Li}, \bibinfo{person}{Yu Pei}, {and}
  \bibinfo{person}{Tian Zhang}.} \bibinfo{year}{2026}\natexlab{}.
\newblock \showarticletitle{Spectrum-Based Failure Attribution for Multi-agent
  Systems}.
\newblock \bibinfo{journal}{\emph{Proceedings of the ACM on Software
  Engineering}} \bibinfo{volume}{3}, \bibinfo{number}{FSE}
  (\bibinfo{year}{2026}), \bibinfo{pages}{1888--1909}.
\newblock
\href{https://doi.org/10.1145/3797113}{doi:\nolinkurl{10.1145/3797113}}


\bibitem[Grosz and Kraus(1996)]%
        {grosz1996collaborative}
\bibfield{author}{\bibinfo{person}{Barbara~J. Grosz} {and}
  \bibinfo{person}{Sarit Kraus}.} \bibinfo{year}{1996}\natexlab{}.
\newblock \showarticletitle{Collaborative Plans for Complex Group Action}.
\newblock \bibinfo{journal}{\emph{Artificial Intelligence}}
  \bibinfo{volume}{86}, \bibinfo{number}{2} (\bibinfo{year}{1996}),
  \bibinfo{pages}{269--357}.
\newblock
\href{https://doi.org/10.1016/0004-3702(95)00103-4}{doi:\nolinkurl{10.1016/0004-3702(95)00103-4}}


\bibitem[Guo et~al\mbox{.}(2024)]%
        {guo2024multiagents}
\bibfield{author}{\bibinfo{person}{Taicheng Guo}, \bibinfo{person}{Xiuying
  Chen}, \bibinfo{person}{Yaqi Wang}, \bibinfo{person}{Ruidi Chang},
  \bibinfo{person}{Shichao Pei}, \bibinfo{person}{Nitesh~V. Chawla},
  \bibinfo{person}{Olaf Wiest}, {and} \bibinfo{person}{Xiangliang Zhang}.}
  \bibinfo{year}{2024}\natexlab{}.
\newblock \showarticletitle{Large Language Model Based Multi-agents: A Survey
  of Progress and Challenges}. In \bibinfo{booktitle}{\emph{Proceedings of the
  Thirty-Third International Joint Conference on Artificial Intelligence,
  {IJCAI-24}}}, \bibfield{editor}{\bibinfo{person}{Kate Larson}} (Ed.).
  \bibinfo{publisher}{International Joint Conferences on Artificial
  Intelligence Organization}, \bibinfo{pages}{8048--8057}.
\newblock
\href{https://doi.org/10.24963/ijcai.2024/890}{doi:\nolinkurl{10.24963/ijcai.2024/890}}
\newblock
\shownote{Survey Track}.


\bibitem[Gupta et~al\mbox{.}(2024)]%
        {gupta-etal-2024-metareflection}
\bibfield{author}{\bibinfo{person}{Priyanshu Gupta}, \bibinfo{person}{Shashank
  Kirtania}, \bibinfo{person}{Ananya Singha}, \bibinfo{person}{Sumit Gulwani},
  \bibinfo{person}{Arjun Radhakrishna}, \bibinfo{person}{Gustavo Soares}, {and}
  \bibinfo{person}{Sherry Shi}.} \bibinfo{year}{2024}\natexlab{}.
\newblock \showarticletitle{{M}eta{R}eflection: Learning Instructions for
  Language Agents using Past Reflections}. In
  \bibinfo{booktitle}{\emph{Proceedings of the 2024 Conference on Empirical
  Methods in Natural Language Processing}},
  \bibfield{editor}{\bibinfo{person}{Yaser Al-Onaizan}, \bibinfo{person}{Mohit
  Bansal}, {and} \bibinfo{person}{Yun-Nung Chen}} (Eds.).
  \bibinfo{publisher}{Association for Computational Linguistics},
  \bibinfo{address}{Miami, Florida, USA}, \bibinfo{pages}{8369--8385}.
\newblock
\href{https://doi.org/10.18653/v1/2024.emnlp-main.477}{doi:\nolinkurl{10.18653/v1/2024.emnlp-main.477}}


\bibitem[Heemsoth and Heinze(2016)]%
        {heemsoth2016reflections}
\bibfield{author}{\bibinfo{person}{Tim Heemsoth} {and} \bibinfo{person}{Aiso
  Heinze}.} \bibinfo{year}{2016}\natexlab{}.
\newblock \showarticletitle{Secondary School Students Learning From Reflections
  on the Rationale Behind Self-Made Errors: A Field Experiment}.
\newblock \bibinfo{journal}{\emph{The Journal of Experimental Education}}
  \bibinfo{volume}{84}, \bibinfo{number}{1} (\bibinfo{year}{2016}),
  \bibinfo{pages}{98--118}.
\newblock
\href{https://doi.org/10.1080/00220973.2014.963215}{doi:\nolinkurl{10.1080/00220973.2014.963215}}


\bibitem[Hong et~al\mbox{.}(2024)]%
        {hong2024metagpt}
\bibfield{author}{\bibinfo{person}{Sirui Hong}, \bibinfo{person}{Mingchen
  Zhuge}, \bibinfo{person}{Jonathan Chen}, \bibinfo{person}{Xiawu Zheng},
  \bibinfo{person}{Yuheng Cheng}, \bibinfo{person}{Jinlin Wang},
  \bibinfo{person}{Ceyao Zhang}, \bibinfo{person}{zili wang},
  \bibinfo{person}{Steven Yau}, \bibinfo{person}{Zijuan Lin},
  \bibinfo{person}{Liyang Zhou}, \bibinfo{person}{Chenyu Ran},
  \bibinfo{person}{Lingfeng Xiao}, \bibinfo{person}{Chenglin Wu}, {and}
  \bibinfo{person}{J\"{u}rgen Schmidhuber}.} \bibinfo{year}{2024}\natexlab{}.
\newblock \showarticletitle{{MetaGPT}: Meta Programming for A Multi-Agent
  Collaborative Framework}. In \bibinfo{booktitle}{\emph{International
  Conference on Learning Representations}},
  \bibfield{editor}{\bibinfo{person}{B.~Kim}, \bibinfo{person}{Y.~Yue},
  \bibinfo{person}{S.~Chaudhuri}, \bibinfo{person}{K.~Fragkiadaki},
  \bibinfo{person}{M.~Khan}, {and} \bibinfo{person}{Y.~Sun}} (Eds.),
  Vol.~\bibinfo{volume}{2024}. \bibinfo{pages}{23247--23275}.
\newblock
\urldef\tempurl%
\url{https://proceedings.iclr.cc/paper_files/paper/2024/file/6507b115562bb0a305f1958ccc87355a-Paper-Conference.pdf}
\showURL{%
\tempurl}


\bibitem[Hsieh et~al\mbox{.}(2024)]%
        {hsieh2024ruler}
\bibfield{author}{\bibinfo{person}{Cheng-Ping Hsieh}, \bibinfo{person}{Simeng
  Sun}, \bibinfo{person}{Samuel Kriman}, \bibinfo{person}{Shantanu Acharya},
  \bibinfo{person}{Dima Rekesh}, \bibinfo{person}{Fei Jia}, {and}
  \bibinfo{person}{Boris Ginsburg}.} \bibinfo{year}{2024}\natexlab{}.
\newblock \showarticletitle{{RULER}: What's the Real Context Size of Your
  Long-Context Language Models?}. In \bibinfo{booktitle}{\emph{First Conference
  on Language Modeling}}.
\newblock
\urldef\tempurl%
\url{https://openreview.net/forum?id=kIoBbc76Sy}
\showURL{%
\tempurl}


\bibitem[Jimenez et~al\mbox{.}(2024)]%
        {jimenez2024swebench}
\bibfield{author}{\bibinfo{person}{Carlos~E Jimenez}, \bibinfo{person}{John
  Yang}, \bibinfo{person}{Alexander Wettig}, \bibinfo{person}{Shunyu Yao},
  \bibinfo{person}{Kexin Pei}, \bibinfo{person}{Ofir Press}, {and}
  \bibinfo{person}{Karthik Narasimhan}.} \bibinfo{year}{2024}\natexlab{}.
\newblock \showarticletitle{{SWE-bench}: Can Language Models Resolve Real-world
  {GitHub} Issues?}. In \bibinfo{booktitle}{\emph{International Conference on
  Learning Representations}}, \bibfield{editor}{\bibinfo{person}{B.~Kim},
  \bibinfo{person}{Y.~Yue}, \bibinfo{person}{S.~Chaudhuri},
  \bibinfo{person}{K.~Fragkiadaki}, \bibinfo{person}{M.~Khan}, {and}
  \bibinfo{person}{Y.~Sun}} (Eds.), Vol.~\bibinfo{volume}{2024}.
  \bibinfo{pages}{54107--54157}.
\newblock
\urldef\tempurl%
\url{https://proceedings.iclr.cc/paper_files/paper/2024/file/edac78c3e300629acfe6cbe9ca88fb84-Paper-Conference.pdf}
\showURL{%
\tempurl}


\bibitem[Li et~al\mbox{.}(2023)]%
        {li2023camel}
\bibfield{author}{\bibinfo{person}{Guohao Li}, \bibinfo{person}{Hasan Hammoud},
  \bibinfo{person}{Hani Itani}, \bibinfo{person}{Dmitrii Khizbullin}, {and}
  \bibinfo{person}{Bernard Ghanem}.} \bibinfo{year}{2023}\natexlab{}.
\newblock \showarticletitle{{CAMEL}: Communicative Agents for "Mind"
  Exploration of Large Language Model Society}. In
  \bibinfo{booktitle}{\emph{Advances in Neural Information Processing
  Systems}}, \bibfield{editor}{\bibinfo{person}{A.~Oh},
  \bibinfo{person}{T.~Naumann}, \bibinfo{person}{A.~Globerson},
  \bibinfo{person}{K.~Saenko}, \bibinfo{person}{M.~Hardt}, {and}
  \bibinfo{person}{S.~Levine}} (Eds.), Vol.~\bibinfo{volume}{36}.
  \bibinfo{publisher}{Curran Associates, Inc.}, \bibinfo{pages}{51991--52008}.
\newblock
\href{https://doi.org/10.52202/075280-2264}{doi:\nolinkurl{10.52202/075280-2264}}


\bibitem[Liu et~al\mbox{.}(2026)]%
        {liu2026seagents}
\bibfield{author}{\bibinfo{person}{Junwei Liu}, \bibinfo{person}{Kaixin Wang},
  \bibinfo{person}{Yixuan Chen}, \bibinfo{person}{Xin Peng},
  \bibinfo{person}{Zhenpeng Chen}, \bibinfo{person}{Lingming Zhang}, {and}
  \bibinfo{person}{Yiling Lou}.} \bibinfo{year}{2026}\natexlab{}.
\newblock \showarticletitle{Large Language Model-Based Agents for Software
  Engineering: A Survey}.
\newblock \bibinfo{journal}{\emph{ACM Transactions on Software Engineering and
  Methodology}} (\bibinfo{date}{March} \bibinfo{year}{2026}).
\newblock
\showISSN{1557-7392}
\href{https://doi.org/10.1145/3796507}{doi:\nolinkurl{10.1145/3796507}}
\newblock
\shownote{Advance online publication}.


\bibitem[Liu et~al\mbox{.}(2024a)]%
        {liu2024lost}
\bibfield{author}{\bibinfo{person}{Nelson~F. Liu}, \bibinfo{person}{Kevin Lin},
  \bibinfo{person}{John Hewitt}, \bibinfo{person}{Ashwin Paranjape},
  \bibinfo{person}{Michele Bevilacqua}, \bibinfo{person}{Fabio Petroni}, {and}
  \bibinfo{person}{Percy Liang}.} \bibinfo{year}{2024}\natexlab{a}.
\newblock \showarticletitle{Lost in the Middle: How Language Models Use Long
  Contexts}.
\newblock \bibinfo{journal}{\emph{Transactions of the Association for
  Computational Linguistics}}  \bibinfo{volume}{12} (\bibinfo{year}{2024}),
  \bibinfo{pages}{157--173}.
\newblock
\href{https://doi.org/10.1162/tacl_a_00638}{doi:\nolinkurl{10.1162/tacl_a_00638}}


\bibitem[Liu et~al\mbox{.}(2024b)]%
        {liu2024agentbench}
\bibfield{author}{\bibinfo{person}{Xiao Liu}, \bibinfo{person}{Hao Yu},
  \bibinfo{person}{Hanchen Zhang}, \bibinfo{person}{Yifan Xu},
  \bibinfo{person}{Xuanyu Lei}, \bibinfo{person}{Hanyu Lai},
  \bibinfo{person}{Yu Gu}, \bibinfo{person}{Hangliang Ding},
  \bibinfo{person}{Kaiwen Men}, \bibinfo{person}{Kejuan Yang},
  \bibinfo{person}{Shudan Zhang}, \bibinfo{person}{Xiang Deng},
  \bibinfo{person}{Aohan Zeng}, \bibinfo{person}{Zhengxiao Du},
  \bibinfo{person}{Chenhui Zhang}, \bibinfo{person}{Sheng Shen},
  \bibinfo{person}{Tianjun Zhang}, \bibinfo{person}{Yu Su},
  \bibinfo{person}{Huan Sun}, \bibinfo{person}{Minlie Huang},
  \bibinfo{person}{Yuxiao Dong}, {and} \bibinfo{person}{Jie Tang}.}
  \bibinfo{year}{2024}\natexlab{b}.
\newblock \showarticletitle{{AgentBench}: Evaluating {LLM}s as Agents}. In
  \bibinfo{booktitle}{\emph{International Conference on Learning
  Representations}}, \bibfield{editor}{\bibinfo{person}{B.~Kim},
  \bibinfo{person}{Y.~Yue}, \bibinfo{person}{S.~Chaudhuri},
  \bibinfo{person}{K.~Fragkiadaki}, \bibinfo{person}{M.~Khan}, {and}
  \bibinfo{person}{Y.~Sun}} (Eds.), Vol.~\bibinfo{volume}{2024}.
  \bibinfo{pages}{52989--53046}.
\newblock
\urldef\tempurl%
\url{https://proceedings.iclr.cc/paper_files/paper/2024/file/e9df36b21ff4ee211a8b71ee8b7e9f57-Paper-Conference.pdf}
\showURL{%
\tempurl}


\bibitem[Luo et~al\mbox{.}(2026)]%
        {luo2026memory}
\bibfield{author}{\bibinfo{person}{Jinghao Luo}, \bibinfo{person}{Yuchen Tian},
  \bibinfo{person}{Chuxue Cao}, \bibinfo{person}{Ziyang Luo},
  \bibinfo{person}{Hongzhan Lin}, \bibinfo{person}{Kaixin Li},
  \bibinfo{person}{Chuyi Kong}, \bibinfo{person}{Ruichao Yang}, {and}
  \bibinfo{person}{Jing Ma}.} \bibinfo{year}{2026}\natexlab{}.
\newblock \showarticletitle{From Storage to Experience: A Survey on the
  Evolution of {LLM} Agent Memory Mechanisms}. In
  \bibinfo{booktitle}{\emph{Findings of the {A}ssociation for {C}omputational
  {L}inguistics: {ACL} 2026}}, \bibfield{editor}{\bibinfo{person}{Maria
  Liakata}, \bibinfo{person}{Viviane~P. Moreira}, \bibinfo{person}{Jiajun
  Zhang}, {and} \bibinfo{person}{David Jurgens}} (Eds.).
  \bibinfo{publisher}{Association for Computational Linguistics},
  \bibinfo{address}{San Diego, California, United States},
  \bibinfo{pages}{41622--41652}.
\newblock
\showISBNx{979-8-89176-395-1}
\href{https://doi.org/10.18653/v1/2026.findings-acl.2069}{doi:\nolinkurl{10.18653/v1/2026.findings-acl.2069}}


\bibitem[Ma et~al\mbox{.}(2024)]%
        {ma2024agentboard}
\bibfield{author}{\bibinfo{person}{Chang Ma}, \bibinfo{person}{Junlei Zhang},
  \bibinfo{person}{Zhihao Zhu}, \bibinfo{person}{Cheng Yang},
  \bibinfo{person}{Yujiu Yang}, \bibinfo{person}{Yaohui Jin},
  \bibinfo{person}{Zhenzhong Lan}, \bibinfo{person}{Lingpeng Kong}, {and}
  \bibinfo{person}{Junxian He}.} \bibinfo{year}{2024}\natexlab{}.
\newblock \showarticletitle{{AgentBoard}: An Analytical Evaluation Board of
  Multi-turn {LLM} Agents}. In \bibinfo{booktitle}{\emph{Advances in Neural
  Information Processing Systems}},
  \bibfield{editor}{\bibinfo{person}{A.~Globerson},
  \bibinfo{person}{L.~Mackey}, \bibinfo{person}{D.~Belgrave},
  \bibinfo{person}{A.~Fan}, \bibinfo{person}{U.~Paquet},
  \bibinfo{person}{J.~Tomczak}, {and} \bibinfo{person}{C.~Zhang}} (Eds.),
  Vol.~\bibinfo{volume}{37}. \bibinfo{publisher}{Curran Associates, Inc.},
  \bibinfo{pages}{74325--74362}.
\newblock
\href{https://doi.org/10.52202/079017-2365}{doi:\nolinkurl{10.52202/079017-2365}}


\bibitem[Mialon et~al\mbox{.}(2024)]%
        {mialon2024gaia}
\bibfield{author}{\bibinfo{person}{Gr\'{e}goire Mialon},
  \bibinfo{person}{Cl\'{e}mentine Fourrier}, \bibinfo{person}{Thomas Wolf},
  \bibinfo{person}{Yann LeCun}, {and} \bibinfo{person}{Thomas Scialom}.}
  \bibinfo{year}{2024}\natexlab{}.
\newblock \showarticletitle{{GAIA}: a benchmark for General {AI} Assistants}.
  In \bibinfo{booktitle}{\emph{International Conference on Learning
  Representations}}, \bibfield{editor}{\bibinfo{person}{B.~Kim},
  \bibinfo{person}{Y.~Yue}, \bibinfo{person}{S.~Chaudhuri},
  \bibinfo{person}{K.~Fragkiadaki}, \bibinfo{person}{M.~Khan}, {and}
  \bibinfo{person}{Y.~Sun}} (Eds.), Vol.~\bibinfo{volume}{2024}.
  \bibinfo{pages}{9025--9049}.
\newblock
\urldef\tempurl%
\url{https://proceedings.iclr.cc/paper_files/paper/2024/file/25ae35b5b1738d80f1f03a8713e405ec-Paper-Conference.pdf}
\showURL{%
\tempurl}


\bibitem[Ni et~al\mbox{.}(2026)]%
        {ni2026trace2skilldistilltrajectorylocallessons}
\bibfield{author}{\bibinfo{person}{Jingwei Ni}, \bibinfo{person}{Yihao Liu},
  \bibinfo{person}{Xinpeng Liu}, \bibinfo{person}{Yutao Sun},
  \bibinfo{person}{Mengyu Zhou}, \bibinfo{person}{Pengyu Cheng},
  \bibinfo{person}{Dexin Wang}, \bibinfo{person}{Erchao Zhao},
  \bibinfo{person}{Xiaoxi Jiang}, {and} \bibinfo{person}{Guanjun Jiang}.}
  \bibinfo{year}{2026}\natexlab{}.
\newblock \bibinfo{title}{{Trace2Skill}: Distill Trajectory-Local Lessons into
  Transferable Agent Skills}.
\newblock
\showeprint[arxiv]{2603.25158}~[cs.AI]
\urldef\tempurl%
\url{https://arxiv.org/abs/2603.25158}
\showURL{%
\tempurl}
\newblock
\shownote{Preprint, version 5}.


\bibitem[Qian et~al\mbox{.}(2024a)]%
        {qian-etal-2024-experiential}
\bibfield{author}{\bibinfo{person}{Chen Qian}, \bibinfo{person}{Yufan Dang},
  \bibinfo{person}{Jiahao Li}, \bibinfo{person}{Wei Liu},
  \bibinfo{person}{Zihao Xie}, \bibinfo{person}{YiFei Wang},
  \bibinfo{person}{Weize Chen}, \bibinfo{person}{Cheng Yang},
  \bibinfo{person}{Xin Cong}, \bibinfo{person}{Xiaoyin Che},
  \bibinfo{person}{Zhiyuan Liu}, {and} \bibinfo{person}{Maosong Sun}.}
  \bibinfo{year}{2024}\natexlab{a}.
\newblock \showarticletitle{Experiential Co-Learning of Software-Developing
  Agents}. In \bibinfo{booktitle}{\emph{Proceedings of the 62nd Annual Meeting
  of the {A}ssociation for {C}omputational {L}inguistics (Volume 1: Long
  Papers)}}, \bibfield{editor}{\bibinfo{person}{Lun-Wei Ku},
  \bibinfo{person}{Andre Martins}, {and} \bibinfo{person}{Vivek Srikumar}}
  (Eds.). \bibinfo{publisher}{Association for Computational Linguistics},
  \bibinfo{address}{Bangkok, Thailand}, \bibinfo{pages}{5628--5640}.
\newblock
\href{https://doi.org/10.18653/v1/2024.acl-long.305}{doi:\nolinkurl{10.18653/v1/2024.acl-long.305}}


\bibitem[Qian et~al\mbox{.}(2024b)]%
        {qian2024chatdev}
\bibfield{author}{\bibinfo{person}{Chen Qian}, \bibinfo{person}{Wei Liu},
  \bibinfo{person}{Hongzhang Liu}, \bibinfo{person}{Nuo Chen},
  \bibinfo{person}{Yufan Dang}, \bibinfo{person}{Jiahao Li},
  \bibinfo{person}{Cheng Yang}, \bibinfo{person}{Weize Chen},
  \bibinfo{person}{Yusheng Su}, \bibinfo{person}{Xin Cong},
  \bibinfo{person}{Juyuan Xu}, \bibinfo{person}{Dahai Li},
  \bibinfo{person}{Zhiyuan Liu}, {and} \bibinfo{person}{Maosong Sun}.}
  \bibinfo{year}{2024}\natexlab{b}.
\newblock \showarticletitle{{C}hat{D}ev: Communicative Agents for Software
  Development}. In \bibinfo{booktitle}{\emph{Proceedings of the 62nd Annual
  Meeting of the {A}ssociation for {C}omputational {L}inguistics (Volume 1:
  Long Papers)}}, \bibfield{editor}{\bibinfo{person}{Lun-Wei Ku},
  \bibinfo{person}{Andre Martins}, {and} \bibinfo{person}{Vivek Srikumar}}
  (Eds.). \bibinfo{publisher}{Association for Computational Linguistics},
  \bibinfo{address}{Bangkok, Thailand}, \bibinfo{pages}{15174--15186}.
\newblock
\href{https://doi.org/10.18653/v1/2024.acl-long.810}{doi:\nolinkurl{10.18653/v1/2024.acl-long.810}}


\bibitem[{Qwen Team}(2026)]%
        {qwen2026design}
\bibfield{author}{\bibinfo{person}{{Qwen Team}}.}
  \bibinfo{year}{2026}\natexlab{}.
\newblock \bibinfo{booktitle}{\emph{On the Design of {Qwen3.8-Next}
  Architecture: Evaluation, Efficiency, and Training Stability}}.
\newblock \bibinfo{type}{Technical Report}. \bibinfo{institution}{Alibaba
  Group}.
\newblock
\urldef\tempurl%
\url{https://github.com/QwenLM/Qwen3.8-Flash-Next/blob/main/tech_report.pdf}
\showURL{%
\tempurl}


\bibitem[Shen et~al\mbox{.}(2026)]%
        {shen-etal-2026-metacognitive}
\bibfield{author}{\bibinfo{person}{Xu Shen}, \bibinfo{person}{Qi Zhang},
  \bibinfo{person}{Song Wang}, \bibinfo{person}{Zhen Tan},
  \bibinfo{person}{Xinyu Zhao}, \bibinfo{person}{Laura Yao},
  \bibinfo{person}{Vaishnav Tadiparthi}, \bibinfo{person}{Hossein~Nourkhiz
  Mahjoub}, \bibinfo{person}{Ehsan Moradi~Pari}, \bibinfo{person}{Kwonjoon
  Lee}, {and} \bibinfo{person}{Tianlong Chen}.}
  \bibinfo{year}{2026}\natexlab{}.
\newblock \showarticletitle{Metacognitive Self-Correction for Multi-Agent
  System via Prototype-Guided Next-Execution Reconstruction}. In
  \bibinfo{booktitle}{\emph{Findings of the {A}ssociation for {C}omputational
  {L}inguistics: {ACL} 2026}}, \bibfield{editor}{\bibinfo{person}{Maria
  Liakata}, \bibinfo{person}{Viviane~P. Moreira}, \bibinfo{person}{Jiajun
  Zhang}, {and} \bibinfo{person}{David Jurgens}} (Eds.).
  \bibinfo{publisher}{Association for Computational Linguistics},
  \bibinfo{address}{San Diego, California, United States},
  \bibinfo{pages}{23320--23337}.
\newblock
\showISBNx{979-8-89176-395-1}
\href{https://doi.org/10.18653/v1/2026.findings-acl.1168}{doi:\nolinkurl{10.18653/v1/2026.findings-acl.1168}}


\bibitem[Shi et~al\mbox{.}(2023)]%
        {shi2023distracted}
\bibfield{author}{\bibinfo{person}{Freda Shi}, \bibinfo{person}{Xinyun Chen},
  \bibinfo{person}{Kanishka Misra}, \bibinfo{person}{Nathan Scales},
  \bibinfo{person}{David Dohan}, \bibinfo{person}{Ed~H. Chi},
  \bibinfo{person}{Nathanael Sch\"{a}rli}, {and} \bibinfo{person}{Denny Zhou}.}
  \bibinfo{year}{2023}\natexlab{}.
\newblock \showarticletitle{Large Language Models Can Be Easily Distracted by
  Irrelevant Context}. In \bibinfo{booktitle}{\emph{Proceedings of the 40th
  International Conference on Machine Learning}}
  \emph{(\bibinfo{series}{Proceedings of Machine Learning Research},
  Vol.~\bibinfo{volume}{202})}, \bibfield{editor}{\bibinfo{person}{Andreas
  Krause}, \bibinfo{person}{Emma Brunskill}, \bibinfo{person}{Kyunghyun Cho},
  \bibinfo{person}{Barbara Engelhardt}, \bibinfo{person}{Sivan Sabato}, {and}
  \bibinfo{person}{Jonathan Scarlett}} (Eds.). \bibinfo{publisher}{PMLR},
  \bibinfo{pages}{31210--31227}.
\newblock
\urldef\tempurl%
\url{https://proceedings.mlr.press/v202/shi23a.html}
\showURL{%
\tempurl}


\bibitem[Shinn et~al\mbox{.}(2023)]%
        {shinn2023reflexion}
\bibfield{author}{\bibinfo{person}{Noah Shinn}, \bibinfo{person}{Federico
  Cassano}, \bibinfo{person}{Ashwin Gopinath}, \bibinfo{person}{Karthik
  Narasimhan}, {and} \bibinfo{person}{Shunyu Yao}.}
  \bibinfo{year}{2023}\natexlab{}.
\newblock \showarticletitle{Reflexion: Language Agents with Verbal
  Reinforcement Learning}. In \bibinfo{booktitle}{\emph{Advances in Neural
  Information Processing Systems}}, Vol.~\bibinfo{volume}{36}.
  \bibinfo{publisher}{Curran Associates, Inc.}, \bibinfo{pages}{8634--8652}.
\newblock
\href{https://doi.org/10.52202/075280-0377}{doi:\nolinkurl{10.52202/075280-0377}}


\bibitem[Sun et~al\mbox{.}(2026)]%
        {sun2026scope}
\bibfield{author}{\bibinfo{person}{Kai Sun}, \bibinfo{person}{Wenqiang Li},
  \bibinfo{person}{Bo Dong}, \bibinfo{person}{Yuxin Lin},
  \bibinfo{person}{Jingyao Zhang}, {and} \bibinfo{person}{Bin Shi}.}
  \bibinfo{year}{2026}\natexlab{}.
\newblock \showarticletitle{Scope Delineation Before Localization: A Two-Stage
  Framework for Enhancing Failure Attribution in Multi-Agent Systems}.
\newblock \bibinfo{journal}{\emph{Proceedings of the AAAI Conference on
  Artificial Intelligence}} \bibinfo{volume}{40}, \bibinfo{number}{39}
  (\bibinfo{year}{2026}), \bibinfo{pages}{33108--33116}.
\newblock
\href{https://doi.org/10.1609/aaai.v40i39.40594}{doi:\nolinkurl{10.1609/aaai.v40i39.40594}}


\bibitem[Tambe(1997)]%
        {tambe1997teamwork}
\bibfield{author}{\bibinfo{person}{Milind Tambe}.}
  \bibinfo{year}{1997}\natexlab{}.
\newblock \showarticletitle{Towards Flexible Teamwork}.
\newblock \bibinfo{journal}{\emph{Journal of Artificial Intelligence Research}}
   \bibinfo{volume}{7} (\bibinfo{year}{1997}), \bibinfo{pages}{83--124}.
\newblock
\href{https://doi.org/10.1613/jair.433}{doi:\nolinkurl{10.1613/jair.433}}


\bibitem[Turpin et~al\mbox{.}(2023)]%
        {turpin2023unfaithful}
\bibfield{author}{\bibinfo{person}{Miles Turpin}, \bibinfo{person}{Julian
  Michael}, \bibinfo{person}{Ethan Perez}, {and} \bibinfo{person}{Samuel
  Bowman}.} \bibinfo{year}{2023}\natexlab{}.
\newblock \showarticletitle{Language Models Don\textquotesingle t Always Say
  What They Think: Unfaithful Explanations in Chain-of-Thought Prompting}. In
  \bibinfo{booktitle}{\emph{Advances in Neural Information Processing
  Systems}}, \bibfield{editor}{\bibinfo{person}{A.~Oh},
  \bibinfo{person}{T.~Naumann}, \bibinfo{person}{A.~Globerson},
  \bibinfo{person}{K.~Saenko}, \bibinfo{person}{M.~Hardt}, {and}
  \bibinfo{person}{S.~Levine}} (Eds.), Vol.~\bibinfo{volume}{36}.
  \bibinfo{publisher}{Curran Associates, Inc.}, \bibinfo{pages}{74952--74965}.
\newblock
\href{https://doi.org/10.52202/075280-3275}{doi:\nolinkurl{10.52202/075280-3275}}


\bibitem[Wang et~al\mbox{.}(2024)]%
        {wang2024agents}
\bibfield{author}{\bibinfo{person}{Lei Wang}, \bibinfo{person}{Chen Ma},
  \bibinfo{person}{Xueyang Feng}, \bibinfo{person}{Zeyu Zhang},
  \bibinfo{person}{Hao Yang}, \bibinfo{person}{Jingsen Zhang},
  \bibinfo{person}{Zhiyuan Chen}, \bibinfo{person}{Jiakai Tang},
  \bibinfo{person}{Xu Chen}, \bibinfo{person}{Yankai Lin},
  \bibinfo{person}{Wayne~Xin Zhao}, \bibinfo{person}{Zhewei Wei}, {and}
  \bibinfo{person}{Jirong Wen}.} \bibinfo{year}{2024}\natexlab{}.
\newblock \showarticletitle{A survey on large language model based autonomous
  agents}.
\newblock \bibinfo{journal}{\emph{Frontiers of Computer Science}}
  \bibinfo{volume}{18}, \bibinfo{number}{6}, Article
  \bibinfo{articleno}{186345} (\bibinfo{date}{March} \bibinfo{year}{2024}),
  \bibinfo{numpages}{26}~pages.
\newblock
\showISSN{2095-2236}
\href{https://doi.org/10.1007/s11704-024-40231-1}{doi:\nolinkurl{10.1007/s11704-024-40231-1}}


\bibitem[Wang et~al\mbox{.}(2025)]%
        {wang2025awm}
\bibfield{author}{\bibinfo{person}{Zora~Zhiruo Wang}, \bibinfo{person}{Jiayuan
  Mao}, \bibinfo{person}{Daniel Fried}, {and} \bibinfo{person}{Graham Neubig}.}
  \bibinfo{year}{2025}\natexlab{}.
\newblock \showarticletitle{Agent Workflow Memory}. In
  \bibinfo{booktitle}{\emph{Proceedings of the 42nd International Conference on
  Machine Learning}} \emph{(\bibinfo{series}{Proceedings of Machine Learning
  Research}, Vol.~\bibinfo{volume}{267})}. \bibinfo{publisher}{PMLR},
  \bibinfo{pages}{63897--63911}.
\newblock
\urldef\tempurl%
\url{https://proceedings.mlr.press/v267/wang25bx.html}
\showURL{%
\tempurl}


\bibitem[Wu et~al\mbox{.}(2024)]%
        {wu2024autogen}
\bibfield{author}{\bibinfo{person}{Qingyun Wu}, \bibinfo{person}{Gagan Bansal},
  \bibinfo{person}{Jieyu Zhang}, \bibinfo{person}{Yiran Wu},
  \bibinfo{person}{Beibin Li}, \bibinfo{person}{Erkang Zhu},
  \bibinfo{person}{Li Jiang}, \bibinfo{person}{Xiaoyun Zhang},
  \bibinfo{person}{Shaokun Zhang}, \bibinfo{person}{Jiale Liu},
  \bibinfo{person}{Ahmed~Hassan Awadallah}, \bibinfo{person}{Ryen~W. White},
  \bibinfo{person}{Doug Burger}, {and} \bibinfo{person}{Chi Wang}.}
  \bibinfo{year}{2024}\natexlab{}.
\newblock \showarticletitle{{AutoGen}: Enabling Next-Gen {LLM} Applications via
  Multi-Agent Conversations}. In \bibinfo{booktitle}{\emph{First Conference on
  Language Modeling}}.
\newblock
\urldef\tempurl%
\url{https://openreview.net/forum?id=BAakY1hNKS}
\showURL{%
\tempurl}


\bibitem[Xi et~al\mbox{.}(2025)]%
        {xi2025agents}
\bibfield{author}{\bibinfo{person}{Zhiheng Xi}, \bibinfo{person}{Wenxiang
  Chen}, \bibinfo{person}{Xin Guo}, \bibinfo{person}{Wei He},
  \bibinfo{person}{Yiwen Ding}, \bibinfo{person}{Boyang Hong},
  \bibinfo{person}{Ming Zhang}, \bibinfo{person}{Junzhe Wang},
  \bibinfo{person}{Senjie Jin}, \bibinfo{person}{Enyu Zhou},
  \bibinfo{person}{Rui Zheng}, \bibinfo{person}{Xiaoran Fan},
  \bibinfo{person}{Xiao Wang}, \bibinfo{person}{Limao Xiong},
  \bibinfo{person}{Yuhao Zhou}, \bibinfo{person}{Weiran Wang},
  \bibinfo{person}{Changhao Jiang}, \bibinfo{person}{Yicheng Zou},
  \bibinfo{person}{Xiangyang Liu}, \bibinfo{person}{Zhangyue Yin},
  \bibinfo{person}{Shihan Dou}, \bibinfo{person}{Rongxiang Weng},
  \bibinfo{person}{Wenjuan Qin}, \bibinfo{person}{Yongyan Zheng},
  \bibinfo{person}{Xipeng Qiu}, \bibinfo{person}{Xuanjing Huang},
  \bibinfo{person}{Qi Zhang}, {and} \bibinfo{person}{Tao Gui}.}
  \bibinfo{year}{2025}\natexlab{}.
\newblock \showarticletitle{The rise and potential of large language model
  based agents: a survey}.
\newblock \bibinfo{journal}{\emph{Science China Information Sciences}}
  \bibinfo{volume}{68}, \bibinfo{number}{2}, Article
  \bibinfo{articleno}{121101} (\bibinfo{date}{Jan.} \bibinfo{year}{2025}),
  \bibinfo{numpages}{44}~pages.
\newblock
\showISSN{1869-1919}
\href{https://doi.org/10.1007/s11432-024-4222-0}{doi:\nolinkurl{10.1007/s11432-024-4222-0}}


\bibitem[Xiong et~al\mbox{.}(2026)]%
        {xiong2026memory}
\bibfield{author}{\bibinfo{person}{Zidi Xiong}, \bibinfo{person}{Yuping Lin},
  \bibinfo{person}{Wenya Xie}, \bibinfo{person}{Pengfei He},
  \bibinfo{person}{Zirui Liu}, \bibinfo{person}{Jiliang Tang},
  \bibinfo{person}{Himabindu Lakkaraju}, {and} \bibinfo{person}{Zhen Xiang}.}
  \bibinfo{year}{2026}\natexlab{}.
\newblock \showarticletitle{How Memory Management Impacts {LLM} Agents: An
  Empirical Study of Experience-Following Behavior}. In
  \bibinfo{booktitle}{\emph{Proceedings of the 64th Annual Meeting of the
  Association for Computational Linguistics (Volume 1: Long Papers)}}.
  \bibinfo{publisher}{Association for Computational Linguistics},
  \bibinfo{address}{San Diego, California, United States},
  \bibinfo{pages}{623--645}.
\newblock
\href{https://doi.org/10.18653/v1/2026.acl-long.27}{doi:\nolinkurl{10.18653/v1/2026.acl-long.27}}


\bibitem[Yang et~al\mbox{.}(2024)]%
        {yang2024sweagent}
\bibfield{author}{\bibinfo{person}{John Yang}, \bibinfo{person}{Carlos
  Jimenez}, \bibinfo{person}{Alexander Wettig}, \bibinfo{person}{Kilian
  Lieret}, \bibinfo{person}{Shunyu Yao}, \bibinfo{person}{Karthik Narasimhan},
  {and} \bibinfo{person}{Ofir Press}.} \bibinfo{year}{2024}\natexlab{}.
\newblock \showarticletitle{{SWE-agent}: Agent-Computer Interfaces Enable
  Automated Software Engineering}. In \bibinfo{booktitle}{\emph{Advances in
  Neural Information Processing Systems 37}} \emph{(\bibinfo{series}{NeurIPS
  2024})}. \bibinfo{publisher}{Neural Information Processing Systems
  Foundation, Inc. (NeurIPS)}, \bibinfo{pages}{50528--50652}.
\newblock
\href{https://doi.org/10.52202/079017-1601}{doi:\nolinkurl{10.52202/079017-1601}}


\bibitem[Yao et~al\mbox{.}(2023)]%
        {yao2023react}
\bibfield{author}{\bibinfo{person}{Shunyu Yao}, \bibinfo{person}{Jeffrey Zhao},
  \bibinfo{person}{Dian Yu}, \bibinfo{person}{Nan Du}, \bibinfo{person}{Izhak
  Shafran}, \bibinfo{person}{Karthik Narasimhan}, {and} \bibinfo{person}{Yuan
  Cao}.} \bibinfo{year}{2023}\natexlab{}.
\newblock \showarticletitle{{ReAct}: Synergizing Reasoning and Acting in
  Language Models}. In \bibinfo{booktitle}{\emph{The Eleventh International
  Conference on Learning Representations}}.
\newblock
\urldef\tempurl%
\url{https://openreview.net/forum?id=WE_vluYUL-X}
\showURL{%
\tempurl}


\bibitem[Yoran et~al\mbox{.}(2024)]%
        {yoran2024assistantbench}
\bibfield{author}{\bibinfo{person}{Ori Yoran}, \bibinfo{person}{Samuel~Joseph
  Amouyal}, \bibinfo{person}{Chaitanya Malaviya}, \bibinfo{person}{Ben Bogin},
  \bibinfo{person}{Ofir Press}, {and} \bibinfo{person}{Jonathan Berant}.}
  \bibinfo{year}{2024}\natexlab{}.
\newblock \showarticletitle{{A}ssistant{B}ench: Can Web Agents Solve Realistic
  and Time-Consuming Tasks?}. In \bibinfo{booktitle}{\emph{Proceedings of the
  2024 Conference on Empirical Methods in Natural Language Processing}},
  \bibfield{editor}{\bibinfo{person}{Yaser Al-Onaizan}, \bibinfo{person}{Mohit
  Bansal}, {and} \bibinfo{person}{Yun-Nung Chen}} (Eds.).
  \bibinfo{publisher}{Association for Computational Linguistics},
  \bibinfo{address}{Miami, Florida, USA}, \bibinfo{pages}{8938--8968}.
\newblock
\href{https://doi.org/10.18653/v1/2024.emnlp-main.505}{doi:\nolinkurl{10.18653/v1/2024.emnlp-main.505}}


\bibitem[Yu et~al\mbox{.}(2026)]%
        {pmlr-v306-yu26x}
\bibfield{author}{\bibinfo{person}{Yifan Yu}, \bibinfo{person}{Moyan Li},
  \bibinfo{person}{Shaoyuan Xu}, \bibinfo{person}{Jinmiao Fu},
  \bibinfo{person}{Xinhai Hou}, \bibinfo{person}{Fan Lai}, {and}
  \bibinfo{person}{Bryan Wang}.} \bibinfo{year}{2026}\natexlab{}.
\newblock \showarticletitle{{CORRECT}: {CO}ndensed e{R}ror {REC}ognition via
  knowledge Transfer in multi-agent systems}. In
  \bibinfo{booktitle}{\emph{Proceedings of the 43rd International Conference on
  Machine Learning}} \emph{(\bibinfo{series}{Proceedings of Machine Learning
  Research}, Vol.~\bibinfo{volume}{306})}. \bibinfo{publisher}{PMLR},
  \bibinfo{pages}{150564--150581}.
\newblock
\urldef\tempurl%
\url{https://proceedings.mlr.press/v306/yu26x.html}
\showURL{%
\tempurl}


\bibitem[Zhang et~al\mbox{.}(2025)]%
        {pmlr-v267-zhang25cq}
\bibfield{author}{\bibinfo{person}{Shaokun Zhang}, \bibinfo{person}{Ming Yin},
  \bibinfo{person}{Jieyu Zhang}, \bibinfo{person}{Jiale Liu},
  \bibinfo{person}{Zhiguang Han}, \bibinfo{person}{Jingyang Zhang},
  \bibinfo{person}{Beibin Li}, \bibinfo{person}{Chi Wang},
  \bibinfo{person}{Huazheng Wang}, \bibinfo{person}{Yiran Chen}, {and}
  \bibinfo{person}{Qingyun Wu}.} \bibinfo{year}{2025}\natexlab{}.
\newblock \showarticletitle{Which Agent Causes Task Failures and When? {O}n
  Automated Failure Attribution of {LLM} Multi-Agent Systems}. In
  \bibinfo{booktitle}{\emph{Proceedings of the 42nd International Conference on
  Machine Learning}} \emph{(\bibinfo{series}{Proceedings of Machine Learning
  Research}, Vol.~\bibinfo{volume}{267})}. \bibinfo{publisher}{PMLR},
  \bibinfo{pages}{76583--76599}.
\newblock
\urldef\tempurl%
\url{https://proceedings.mlr.press/v267/zhang25cq.html}
\showURL{%
\tempurl}


\bibitem[Zhao et~al\mbox{.}(2024)]%
        {zhao2024expel}
\bibfield{author}{\bibinfo{person}{Andrew Zhao}, \bibinfo{person}{Daniel
  Huang}, \bibinfo{person}{Quentin Xu}, \bibinfo{person}{Matthieu Lin},
  \bibinfo{person}{Yong-Jin Liu}, {and} \bibinfo{person}{Gao Huang}.}
  \bibinfo{year}{2024}\natexlab{}.
\newblock \showarticletitle{{ExpeL}: {LLM} Agents Are Experiential Learners}.
\newblock \bibinfo{journal}{\emph{Proceedings of the AAAI Conference on
  Artificial Intelligence}} \bibinfo{volume}{38}, \bibinfo{number}{17}
  (\bibinfo{year}{2024}), \bibinfo{pages}{19632--19642}.
\newblock
\href{https://doi.org/10.1609/aaai.v38i17.29936}{doi:\nolinkurl{10.1609/aaai.v38i17.29936}}


\bibitem[Zheng et~al\mbox{.}(2023)]%
        {zheng2023judging}
\bibfield{author}{\bibinfo{person}{Lianmin Zheng}, \bibinfo{person}{Wei-Lin
  Chiang}, \bibinfo{person}{Ying Sheng}, \bibinfo{person}{Siyuan Zhuang},
  \bibinfo{person}{Zhanghao Wu}, \bibinfo{person}{Yonghao Zhuang},
  \bibinfo{person}{Zi Lin}, \bibinfo{person}{Zhuohan Li},
  \bibinfo{person}{Dacheng Li}, \bibinfo{person}{Eric Xing},
  \bibinfo{person}{Hao Zhang}, \bibinfo{person}{Joseph Gonzalez}, {and}
  \bibinfo{person}{Ion Stoica}.} \bibinfo{year}{2023}\natexlab{}.
\newblock \showarticletitle{Judging {LLM}-as-a-Judge with {MT-Bench} and
  {Chatbot Arena}}. In \bibinfo{booktitle}{\emph{Advances in Neural Information
  Processing Systems}}, \bibfield{editor}{\bibinfo{person}{A.~Oh},
  \bibinfo{person}{T.~Naumann}, \bibinfo{person}{A.~Globerson},
  \bibinfo{person}{K.~Saenko}, \bibinfo{person}{M.~Hardt}, {and}
  \bibinfo{person}{S.~Levine}} (Eds.), Vol.~\bibinfo{volume}{36}.
  \bibinfo{publisher}{Curran Associates, Inc.}, \bibinfo{pages}{46595--46623}.
\newblock
\href{https://doi.org/10.52202/075280-2020}{doi:\nolinkurl{10.52202/075280-2020}}


\bibitem[Zhu et~al\mbox{.}(2026)]%
        {zhu-etal-2026-raffles}
\bibfield{author}{\bibinfo{person}{Chenyang Zhu}, \bibinfo{person}{Spencer
  Hong}, \bibinfo{person}{Jingyu Wu}, \bibinfo{person}{Kushal Chawla},
  \bibinfo{person}{Yuhui Tang}, \bibinfo{person}{Youbing Yin},
  \bibinfo{person}{Nathan Wolfe}, \bibinfo{person}{Erin Babinsky}, {and}
  \bibinfo{person}{Daben Liu}.} \bibinfo{year}{2026}\natexlab{}.
\newblock \showarticletitle{{RAFFLES}: Reasoning-based Attribution of Faults
  for {LLM} Systems}. In \bibinfo{booktitle}{\emph{Proceedings of the 19th
  Conference of the European Chapter of the Association for Computational
  Linguistics (Volume 1: Long Papers)}}. \bibinfo{publisher}{Association for
  Computational Linguistics}, \bibinfo{address}{Rabat, Morocco},
  \bibinfo{pages}{7659--7688}.
\newblock
\href{https://doi.org/10.18653/v1/2026.eacl-long.359}{doi:\nolinkurl{10.18653/v1/2026.eacl-long.359}}


\bibitem[Zhu et~al\mbox{.}(2025)]%
        {zhu2025multiagentbench}
\bibfield{author}{\bibinfo{person}{Kunlun Zhu}, \bibinfo{person}{Hongyi Du},
  \bibinfo{person}{Zhaochen Hong}, \bibinfo{person}{Xiaocheng Yang},
  \bibinfo{person}{Shuyi Guo}, \bibinfo{person}{Zhe Wang},
  \bibinfo{person}{Zhenhailong Wang}, \bibinfo{person}{Cheng Qian},
  \bibinfo{person}{Xiangru Tang}, \bibinfo{person}{Heng Ji}, {and}
  \bibinfo{person}{Jiaxuan You}.} \bibinfo{year}{2025}\natexlab{}.
\newblock \showarticletitle{{M}ulti{A}gent{B}ench : Evaluating the
  Collaboration and Competition of {LLM} agents}. In
  \bibinfo{booktitle}{\emph{Proceedings of the 63rd Annual Meeting of the
  {A}ssociation for {C}omputational {L}inguistics (Volume 1: Long Papers)}},
  \bibfield{editor}{\bibinfo{person}{Wanxiang Che}, \bibinfo{person}{Joyce
  Nabende}, \bibinfo{person}{Ekaterina Shutova}, {and}
  \bibinfo{person}{Mohammad~Taher Pilehvar}} (Eds.).
  \bibinfo{publisher}{Association for Computational Linguistics},
  \bibinfo{address}{Vienna, Austria}, \bibinfo{pages}{8580--8622}.
\newblock
\showISBNx{979-8-89176-251-0}
\href{https://doi.org/10.18653/v1/2025.acl-long.421}{doi:\nolinkurl{10.18653/v1/2025.acl-long.421}}


\end{thebibliography}

\appendix
\section{Core Prompt Instructions}
\label{app:prompts}

This appendix presents LEAF's task instructions, with file-handling and serialization details omitted. Role and stage names follow Section~\ref{sec:approach}. Braced placeholders identify the supplied materials; output requirements specify the content returned by each role.

\subsection{Initial Guide and Attribution Analysis}
\label{app:shared-prompts}

The initial guide is shared across stages. The attribution agent forms the initial analysis using the original case materials and initial guide, without the ground-truth attribution or its accompanying explanation. The analysis-recording instructions also apply during both review paths.

\begin{lstlisting}[style=leafprompt,caption={Initial Guide.},label={lst:initial-guide}]
# Investigating a Failed Run

Build an explanation of the failure from the recorded sequence, using the task's attribution criteria to compare plausible causes. The following route helps organize the investigation; revisit earlier findings as the evidence changes.

## Locate the failure

Read the original task and inspect the recorded outcome. Identify the concrete difference between what was required and what was produced. Locate the messages, results, or artifacts that show this difference.

## Reconstruct how it arose

Trace the failed result back through the information and actions it depended on. Read the relevant sequence forward to check what each participant received, did, and passed onward. Expand to surrounding steps when an input or consequence is unclear.

Keep references to the records supporting the explanation. Separate what those records show from the assumptions needed to connect them.

## Compare candidate causes

Compare the agents whose actions or omissions could explain the incorrect result. Examine what each received, what it did, and how its contribution affected subsequent work and the outcome.

For a leading candidate agent, read its earlier steps to locate its first mistake. Use the later sequence to check how the error developed: whether it was corrected, persisted, or was compounded by another agent. Revisit the attribution when these records support a different explanation.

## Make the attribution

Select the agent and step best supported by the comparison. Explain the connection to the failure and why the strongest alternative is less supported. Where the available record leaves a material distinction unresolved, state the uncertainty while making the required selection.
\end{lstlisting}
\begin{lstlisting}[style=leafprompt,caption={Initial Analysis Formation.},label={lst:analysis-recording}]
Attribution task description and original case materials: {case_materials}
Initial guide: {initial_guide}

Complete the attribution task using the supplied case materials. Consult the initial guide as you work through the case, and draw on its guidance where helpful.

Use the attribution analysis to organize findings, examine interpretations, and update your current judgments as your understanding changes. Retain the supplied boundaries of the attribution task under Task requirements.

Execution findings
Under Outcome, describe the discrepancy between the recorded run's outcome and the original task's objective. Under Observations, record verified findings and derived results, with source locations. These findings may inform several candidates and may be retained before a candidate is formed or after one is excluded.

Candidate assessments
Each candidate corresponds to one original step. Describe what actually happened at that step and relevant subsequent events separately from how these facts support or weaken an attribution explanation. Retain contrary evidence and unresolved questions.

Attribution
Record the current attribution. Explain the choice among candidates, the grounds for that choice, and gaps affecting it. The attribution explanation summarizes the main grounds; retain detailed analysis in the relevant sections.

During review, explain the findings, their effect on the prior interpretation, and why the judgment is retained or revised in the relevant candidate assessment or attribution comparison. New evidence, reinterpretation of existing evidence, or corrected inferences may change your understanding. Record substantive changes in reasoning even when the attribution is unchanged. Ordinary wording, formatting, or reference adjustments need no separate account.

Keep each candidate linked to the same original step across stages; record a different step as a new candidate. If an action and its returned result occupy different records, identify both locations.

When guidance materially affects an interpretation or candidate choice, identify the relevant sentence or section and explain its application to this case in the candidate assessment or attribution comparison. When reviewing the guidance or its use, record the findings and reasons for retaining or revising the judgment there.

Cite the original case materials directly. Identify steps, fields, or ranges in the prose. For derived results, retain input locations, processing method, coverage, and results so later stages can verify them.

Output
Provide the attribution analysis and complete attribution required by the task. The attributed step must match the selected candidate's original step; identify the agent according to the original records and attribution task requirements.
\end{lstlisting}

\subsection{Analysis Review}
\label{app:analysis-prompts}

Ground-truth-guided review uses the ground-truth attribution and any accompanying explanation. In critique-guided review, the analysis reviewer generates critiques and the attribution agent reassesses the initial analysis using the original case materials; neither receives the ground-truth attribution or its accompanying explanation.

\begin{lstlisting}[style=leafprompt,caption={Ground-Truth-Guided Review.},label={lst:ground-truth-review}]
Task description and original case materials: {case_materials}
Analysis and attribution under review: {analysis}
After critique-guided review, initial analysis, critiques, and responses: {prior_review_materials}
Ground-truth attribution, with any accompanying explanation: {ground_truth_attribution}
Initial guide: {initial_guide}

Consult the initial guide as you work through the case, and draw on its guidance where helpful.

Review context
If the initial attribution disagrees with the ground-truth attribution, re-examine the initial analysis using the annotation.

If the initial attribution was correct but became incorrect after critique-guided review, compare the initial and reviewed analyses, critiques, and responses to examine the reasons for changing or retaining judgments.

Use the annotated agent and step, with any accompanying explanation, as leads for investigation. Verify the descriptions of behavior and attribution reasoning against the original materials. Examine the existing analysis and any guidance and use of guidance that affected it. Distinguish a mismatch in the guidance itself from its misapplication. Form the current judgment from the findings and valid inferences.

Update the attribution analysis using the shared analysis-recording instructions.

The reviewed analysis stores the current judgment; the previously submitted attribution remains in its original analysis. When a current choice can be made, retain the complete attribution and accurately record its grounds and gaps. An attribution need not be fully established to record a reasoned current choice.

If withdrawing the current choice, record that no candidate is currently selected and explain the lack of established grounds in the attribution comparison.

Output
Provide the reviewed attribution analysis and current attribution.
\end{lstlisting}
\begin{lstlisting}[style=leafprompt,caption={Analysis Reviewer.},label={lst:analysis-reviewer}]
Task description and original case materials: {case_materials}
Initial analysis and attribution: {initial_analysis}
Initial guide: {initial_guide}

Review the existing attribution analysis and attribution against the task description and original case materials. Examine whether its findings and inferences hold.

Read the initial analysis to understand its claims. Follow its source references to the original materials, and also inspect relevant uncited records. Consult the initial guide as you work through the case, and draw on its guidance where helpful. Consider guidance that affected the analysis and its use, distinguishing a defect in the guidance from its misapplication.

For a guide-related problem, identify the original sentence or section and use the execution records to explain whether the guidance mismatches the case or was misapplied.

Identify specific problems that matter to the analysis or judgment: unsupported premises or inferences, discrepancies with the records, or overlooked evidence. Explain which claim is questioned, what the relevant materials show, and why the discrepancy matters. For overlooked evidence, identify the record location and its implications.

Do not treat accurately stated uncertainty, a reasoned choice under limited evidence, or citation issues alone as substantive problems. If no actionable question is found, raise no critiques.

Output
For each critique, locate the affected part of the initial analysis and state the specific question, the relevant material locations, and the evidence supporting it. Together, the question and its basis must explain the issue and its grounds.
\end{lstlisting}
\begin{lstlisting}[style=leafprompt,caption={Critique-Guided Review.},label={lst:reassessment}]
Task description and original case materials: {case_materials}
Initial analysis and attribution: {initial_analysis}
Critiques: {critiques}
Initial guide: {initial_guide}

Consult the initial guide as you work through the case, and draw on its guidance where helpful.

Verify both the existing analysis and the critiques against the original materials. Examine any guidance and use of guidance that affected the analysis, distinguishing a mismatch in the guidance itself from its misapplication. Retain or revise the judgment based on the findings and valid inferences. If the original claim exceeds what has been verified, adjust its explanation and evidential status accordingly.

Update the attribution analysis using the shared analysis-recording instructions.

Output
Retain the complete current attribution in the reviewed analysis, following the task's agent and original-step requirements.

Provide one response for every supplied critique, allowing a reader to locate the review findings, reasons for retaining or changing the original judgment, and remaining limitations. Prefer references to the relevant explanation in the reviewed analysis; include any necessary explanation not recorded there in the response itself.
\end{lstlisting}

\subsection{Learning from Analysis Evolution}
\label{app:experience-prompts}

The learner and experience reviewer can inspect the initial and reviewed analyses, critiques and responses, original case materials, and ground-truth attribution with any accompanying explanation.

\begin{lstlisting}[style=leafprompt,caption={Learner.},label={lst:experience-learning}]
Original case materials: {case_materials}
Attribution analyses and their relationships: {analyses}
Critiques and responses, when present: {critiques_and_responses}
Ground-truth attribution, with any accompanying explanation: {ground_truth_attribution}
Initial guide: {initial_guide}

Extract experience from this investigation that can help with similar new cases. Use the actual findings, interpretations, and justified revisions to explain what a new reader can use and why the materials support it. You may submit zero, one, or multiple experience items.

Original records provide case facts; the analysis stores the attribution agent's findings and interpretations. Critiques, responses, and the ground-truth attribution with any accompanying explanation provide leads for verification. Their descriptions of behavior and causal explanations still require record support. Experience rests on actual findings and valid inferences; a correct attribution for this case does not establish its usefulness elsewhere.

Learning from the investigation
You are responsible for proposing knowledge, investigative actions, procedures, and relationships between them, and explaining their grounds. Later stages compare cases and edit the final guide.

Look for useful experience in investigation difficulties, important findings, and justified corrections. Compare the analysis versions to identify which examinations confirmed or changed the original interpretation. When critiques are involved, read them together with their responses. For revisions following evaluation, compare the evaluated analysis with the subsequent review. The supplied analysis relationships identify which version was evaluated. Changes in attribution and the order of the analyses help trace how the reasoning was reviewed; validity depends on what examination established.

Organize experience items according to whether a new reader can understand and use them independently. Keep the conditions, technical rationale, and limitations needed for the same use together. Sharing an attribution or goal does not justify combining distinct uses. Not every finding or investigation step warrants a separate item.

Writing for new cases
State the applicable situation, knowledge or procedure, and necessary technical grounds and limitations. Retain domain facts, formulas, mechanisms, and general parameters. Explain what the reader should inspect and which judgments the findings justify. If proposing ranking, exclusion, attribution, or stopping, explain how the evidence warrants that inference. Match the conclusion's strength and scope to the grounds; co-occurrence alone does not establish these relationships.

The title names the help provided; the summary briefly describes the difficulty and type of help. Develop the procedure, judgment rule, and validity conditions in the body. Keep the title, summary, and body consistent in scope.

Use supporting evidence and reasoning to explain how this case supports the item. Distinguish observations from interpretations; describe case objects, values, sequence, necessary premises, and inferences, citing actual materials. Keep this case-specific account in the supporting evidence and reasoning and write the body for new cases.

Compare every experience item with the initial guide, which the attribution agent also received; its actual use is recorded in the analysis. Identify whether the experience adds guidance, extends existing guidance, or corrects it by replacement, simplification, or deletion. For an extension or correction, locate the original sentence or section of the initial guide in the body and state the change. Use the recorded application and review to distinguish a problem in the guide from its use; explain the grounds in the supporting evidence and reasoning. Submit the experience item itself; later editing preserves unaffected guidance.

Reapplying the item to its source case
Apply the item's actual conditions to this case: where do they hold, what would a reader conclude, and do the records justify that result or provide a counterexample? For capabilities, permissions, or feasible continuation, verify the actions and constraints at the time. Distinguish what happened from what remained possible. Evaluate compound conditions in full.

If only a narrower claim is supported, revise the title, summary, and body together. New conditions also require evidence. Record substantive verification and revision reasons in the supporting evidence and reasoning. Express unexecuted improvements as suggestions, distinguishing them from verified results. Return an empty collection when no useful experience is supported.

Output
For each proposed experience item, provide a title, summary, and full text; state its addition, extension, or correction to the initial guide; and provide supporting claims, reasoning, and references to the supplied analysis versions and case materials.
\end{lstlisting}
\begin{lstlisting}[style=leafprompt,caption={Experience Reviewer.},label={lst:experience-review}]
Proposed experience items and supporting evidence and reasoning: {experience_items}
Attribution analyses and their relationships: {analyses}
Critiques and responses, when present: {critiques_and_responses}
Ground-truth attribution, with any accompanying explanation: {ground_truth_attribution}
Original case materials: {case_materials}
Initial guide: {initial_guide}

Independently review these experience items and determine whether a new reader can use them as written in similar cases. Verify facts, necessary premises, and inferences, and give ACCEPT or REJECT with reasons for each item. Reliability takes priority over quantity: acceptance requires evidence for the intended use; rejection does not require first proving the opposite conclusion.

You may inspect the full items, complete analyses from all case stages, critiques and responses, the ground-truth attribution and accompanying explanation, and all supplied original materials, including uncited records.

Original records provide facts; the analyses preserve the attribution agent's findings and interpretations. The ground-truth attribution and accompanying explanation provide leads, whose behavioral descriptions and causal explanations still require verification. Agreement with the ground-truth attribution does not establish the experience's validity.

Examining the item
For every claim affecting use, consider the intended use jointly expressed by title, summary, and body. Determine what the records show, what the author infers, and whether that inference warrants the judgment recommended to the reader. Evaluate investigative actions separately from ranking, exclusion, localization, or stopping based on their findings, explaining how the former justifies the latter.

Distinguish inherited findings from new inferences. The author may go beyond upstream reports, but the facts, technical premises, and inferences must independently hold. Citations, upstream agreement, and recorded assessments of the current attribution locate and contextualize a claim; actual materials and valid inferences provide its grounds.

Follow the supplied relationships between analyses to compare findings, interpretations, and revision reasons. For experience involving critiques or changed judgments, inspect the critique, response, and review findings to determine whether the author accurately uses them. Distinguish the evaluated attribution from the current judgment after review. Experience rests on actual examination, not version order.

For rules testable in this case, inspect relevant locations under the stated conditions and seek records contradicting the conclusion while those conditions hold. For absence claims, examine record coverage and distinguish counterexamples, unmet conditions, and missing coverage. For capabilities, permissions, or feasible continuation, examine the actions and constraints at the time; distinguish not occurring from being impossible. Evaluate compound conditions in full.

Determine whether a new reader can recognize applicability and use the body from task materials. Retain necessary technical details, general parameters, and limitations; case-specific values, sequence, annotations, and changes in attribution belong in the source account. An item dependent on information exclusive to this case, or merely restating task requirements, does not provide transferable help.

Compare the proposed guide update with the initial guide. An addition must provide new guidance; an extension or correction must locate the affected sentence or section and explain the change and its grounds. The attribution agent also received the initial guide. For corrections, use its actual application, review, and revision to distinguish a guide problem from a use problem. Reject an item already fully covered by the initial guide without an addition or justified correction. Later stages handle cross-case relationships and final organization.

Verdict and reasons
ACCEPT: every claim affecting use has the necessary facts, premises, and inferences; the item helps with new cases and its stated change matches the initial guide. Assess short knowledge items and limited suggestions by their actual commitments. Finding no counterexample is not sufficient without positive grounds.

REJECT: the substantive use depends on incorrect facts, a counterexample holds under its own conditions, or necessary premises or inferential links remain unestablished after examination. Also reject a mismatch in guide-update intent or applicability that must be reconstructed. If validity requires adding conditions, narrowing scope, withdrawing advice, or changing the conclusion, reject the whole current item. Other useful parts do not compensate for this gap. Formatting or meaning-preserving wording issues alone do not affect eligibility.

Output
For each experience item, return ACCEPT or REJECT with a reason identifying the relevant wording, examined locations, and grounds. For acceptance, explain how the evidence justifies the intended use. For rejection, explain how the specific gap or counterexample affects that use. Preserve references to analysis versions or original materials. Accepted items proceed unchanged.
\end{lstlisting}

\subsection{Cross-Case Generalization}
\label{app:generalization-prompts}

The cross-case learner compares accepted experience items and edits the learned guide. Listings~\ref{lst:group-comparison} and~\ref{lst:final-guide-editing} present the separate prompts for hierarchical synthesis and updating the initial guide. These instructions retain the experimental prompts' requirement to preserve claims and relationships justified by the source experience.

\begin{lstlisting}[style=leafprompt,caption={Cross-Case Learner: Hierarchical Synthesis.},label={lst:group-comparison}]
Accepted experience items and supporting evidence and reasoning: {accepted_experience}
Source analyses, case materials, and experience review decisions: {source_materials}
Initial guide: {initial_guide}

Organize this group of experience items against the initial guide, resolving duplication, complementarity, conflicts, and competing edits. Provide complete guidance or explicit changes, with reasons, for higher-level comparison and final editing.

Every experience item refers to the same initial guide. Experience authors propose and justify knowledge, procedures, and relationships. Your role is comparison, selection, and meaning-preserving editing. Original experience items have passed experience review; retain that assessment for independently valid guidance. Still examine whether combination and editing change the intended use. Revisit sources for specific conflicts or doubts.

Comparison and selection
Compare the objects examined, applicability conditions, and judgments permitted by each contribution. Identify duplication, complementarity, and conflicts with other experience items and the initial guide. When several instructions apply together, determine whether their results can be followed simultaneously. When they apply in different situations, identify the conditions in their original wording that distinguish those situations. In your reasons, cite the relevant wording, shared conditions, and respective results.

When resolving a conflict or doubt requires facts, use the supporting evidence and reasoning to locate the relevant analyses, experience-review reasons, and necessary original materials. Test competing judgments and counterexamples under the original conditions in actual cases. For feasible actions, verify the capabilities, permissions, and constraints at the time; evaluate compound conditions in full. Hypothetical scenarios may aid comparison, but actual records supply factual evidence. Frequency of co-occurrence and number of aggregation levels do not strengthen a conclusion.

If the evidence resolves a conflict, select the valid experience item or retain each under conditions already stated in the originals. Reject the whole current item if necessary premises or inferences lack evidence, or a counterexample within its conditions remains unresolved. Also reject an item that would require newly adding conditions, withdrawing its intended use, or weakening its conclusion to become valid. Retain other independently valid guidance as usual.

Preserving meaning
Express duplicate guidance once. Place related knowledge and conditions where they are used, while keeping independent guidance identifiable. When shortening or combining items, preserve technical content, key limitations, and established links between observations, investigation, and judgments. Compare the edited text with the originals for broadened applicability or conclusions. Use ordering, dependencies, priorities, and sufficient conditions only when the original contributions proposed and justified them.

Passing results upward
Return zero, one, or multiple contributions; grouping only limits the processing scope. Each contribution provides complete guidance or an explicit change relative to the initial guide. Extensions and corrections retain the affected original sentence or section, the change, and its grounds.

Preserve the adopted content and sources in full. Reasons explain relationships already resolved and issues still requiring comparison at higher levels.

Output
Provide the complete selected guidance or explicit changes to the initial guide, together with sources and decision reasons.
\end{lstlisting}
\begin{lstlisting}[style=leafprompt,caption={Cross-Case Learner: Update Initial Guide.},label={lst:final-guide-editing}]
Group outputs and their decision reasons: {group_outputs}
Original experience items and supporting evidence and reasoning: {accepted_experience}
Source analyses, case materials, and experience review decisions: {source_materials}
Initial guide: {initial_guide}

Compare the supplied experience, resolve duplication, conflicts, and competing changes to existing guidance, and incorporate the adopted content into the guide. Produce a coherent, reliable guide that new readers can use.

Every experience item refers to the same initial guide. Experience authors propose and justify knowledge, procedures, and relationships. Your role is comparison, selection, and meaning-preserving editing. Original experience items have passed experience review; retain that assessment for independently valid guidance. Still examine whether combination and editing change the intended use. Revisit sources for specific conflicts or doubts.

Comparing group results
Primarily compare the experience and decision reasons already produced by the child groups; retain resolved within-group relationships. Focus on cross-group duplication, guidance that applies under shared conditions but yields different results, and competing edits to the same location in the initial guide. Revisit originals and sources for those issues.

When changing a child-group decision, address its original reason and explain the grounds. When reconsidering an excluded original experience item, verify that a cited evidential gap or counterexample has been resolved; for duplication or organizational choices, explain the different selection at this level.

Comparison and selection
Compare the objects examined, applicability conditions, and judgments permitted by each contribution. Identify duplication, complementarity, and conflicts with other experience items and the initial guide. When several instructions apply together, determine whether their results can be followed simultaneously. When they apply in different situations, identify the conditions in their original wording that distinguish those situations. In your reasons, cite the relevant wording, shared conditions, and respective results.

When resolving a conflict or doubt requires facts, use the supporting evidence and reasoning to locate the relevant analyses, experience-review reasons, and necessary original materials. Test competing judgments and counterexamples under the original conditions in actual cases. For feasible actions, verify the capabilities, permissions, and constraints at the time; evaluate compound conditions in full. Hypothetical scenarios may aid comparison, but actual records supply factual evidence. Frequency of co-occurrence and number of aggregation levels do not strengthen a conclusion.

If the evidence resolves a conflict, select the valid experience item or retain each under conditions already stated in the originals. Reject the whole current item if necessary premises or inferences lack evidence, or a counterexample within its conditions remains unresolved. Also reject an item that would require newly adding conditions, withdrawing its intended use, or weakening its conclusion to become valid. Retain other independently valid guidance as usual.

Preserving meaning
Express duplicate guidance once. Place related knowledge and conditions where they are used, while keeping independent guidance identifiable. When shortening or combining items, preserve technical content, key limitations, and established links between observations, investigation, and judgments. Compare the edited text with the originals for broadened applicability or conclusions. Use ordering, dependencies, priorities, and sufficient conditions only when the original contributions proposed and justified them.

Editing the final guide
Apply adopted additions and extensions to the initial guide. Implement justified corrections, including replacement, simplification, or deletion and the older guidance affected. Preserve unaffected valid content and reorganize sections for readers. Submit the complete body, even for a local change.

Reread the whole guide against the initial guide and the adopted contributions. Verify that changes were implemented, no content was lost, instructions can be used together, and editing introduced no meaning absent from the originals. State knowledge, procedures, and applicability conditions directly in the guide. Keep source accounts and editing notes in the learning records.

Output
Provide the complete learned guide, the adopted sources, and reasons for any changed decisions. If there is no net change, retain the initial guide.
\end{lstlisting}

\end{document}